\documentclass[11pt]{article}
\usepackage[preprint]{acl}
\usepackage{times}
\usepackage{latexsym}
\usepackage[T1]{fontenc}
\usepackage[utf8]{inputenc}
\usepackage{microtype}
\usepackage{graphicx}
\usepackage{stfloats} 
\usepackage{flafter} 
\usepackage{booktabs,array,amsmath,amssymb}
\usepackage{algorithm,algpseudocode}
\hypersetup{hidelinks}
\newcommand{\method}{MOV-Evol}
\hypersetup{pdftitle={MOV-Evol: Evolving Procedural Memory for Agents Through Maturation, Orchestration, and Valuation},pdfauthor={Jiayi Tan}}
\title{\method{}: Evolving Procedural Memory for Agents\protect\\
Through Maturation, Orchestration, and Valuation}
\author{Jiayi Tan \\
  National University of Singapore \\
  \texttt{e0546291@u.nus.edu}}
\begin{document}
\maketitle
\begin{abstract}
\method{}'s memory stores instructions the agent writes from its own
experience and can consult on later tasks. One ALFWorld procedure for examining an
object tells the agent to pick it up before turning on the desk lamp.
During \emph{Maturation}, the agent chooses which task records to combine
and proposes when the resulting procedure applies. Its procedural memory
keeps each procedure with the records it came from.
\emph{Orchestration} assigns roles to
selected entries. Primary entries guide action, while supporting entries
qualify instructions or flag unresolved conflicts. Offline \emph{Valuation} assesses later
uses of each exact version, discounting redundant positive evidence and
tracking reuse quality and harm separately.
On 134 unseen ALFWorld games, \method{} solves 130 with GLM-5.3
and 123 with Qwen3.8 using frozen GLM-derived memories. With Qwen3.8,
No Memory solves 101 games. Half of the 22-game difference comes from
two-object tasks, where \method{} solves 15 of 17 and No Memory solves four.
Memento-Skills solves 122 games with the same actor.
Only the comparison with No Memory clears the threshold after correction
for five Qwen3.8 comparisons.
Separate memory-removal and fixed-role ablations remain inconclusive.
We compared Maturation with a one-pass control that wrote procedures
directly from the same episodes. Maturation retained one more rule in
five of six matched bank pairs (one tie, exact $p=0.0625$).
In a separate study, the actor received Maturation's placement procedure
on all 12 unseen games and the control's on 10.
Both agents solved all 12.
\end{abstract}

\begin{figure*}[t]
\centering
\includegraphics[width=5.5in]{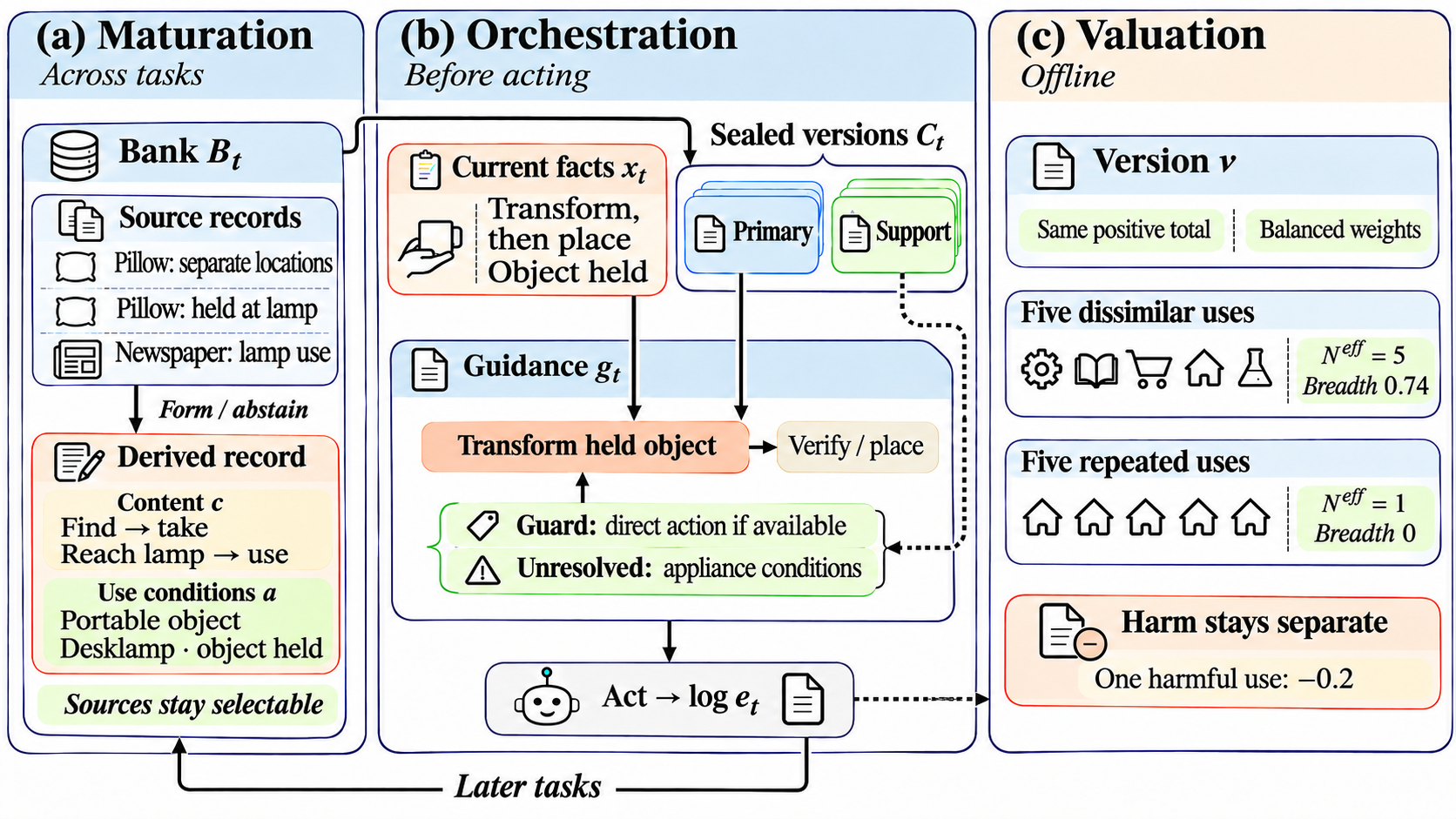}
\caption{Three complementary interfaces, illustrated with separate cases.
Through Maturation the agent builds a lamp-use procedure from earlier
tasks and keeps its sources available (Figure~\ref{fig:maturation-lineage}). Orchestration
combines a sealed set and current facts in the constructed held-object task;
support qualifies the primary action. Completed logs inform later bank updates
and independent offline Valuation of an exact version. The constructed
comparison uses five equal positive contributions totaling \(1\) and one harmful
impact of \(-0.2\): mutually dissimilar versus identical positive uses yield
\(N^{\mathrm{eff}}=5\) versus \(1\) and breadth \(0.74\) versus \(0\) at
\(\tau=3\). Figures~\ref{fig:composition-case}--\ref{fig:valuation-example}
detail the interfaces and arithmetic; these examples do not establish a
behavioral benefit.}
\label{fig:method}
\end{figure*}

\section{Introduction}
\label{sec:introduction}

An ALFWorld agent's memory contained three records about examining a
pillow or a newspaper under a desk lamp. Each task required the agent
to hold the object before turning on the light. During training, the
agent combined those records into a procedure for
examining a portable object (Figure~\ref{fig:maturation-lineage}).
Its procedural memory kept the original examples alongside the shared
instruction. On a new task, the agent must decide which parts still apply.

Agents can save feedback from earlier attempts~\citep{shinn2023reflexion}
and extract lessons across tasks~\citep{zhao2024expel}. Agent Workflow
Memory extracts reusable routines~\citep{wang2025awm}, and MemP retrieves
procedures with their source trajectories~\citep{fang-etal-2026-memp}.
EverMemOS preserves links to source experiences~\citep{hu-etal-2026-evermemos}.
MSCE and BASM specify when a skill applies~\citep{tang2026msce,lin-etal-2026-imitate}.
When several entries guide one task, its outcome alone says little about
which instruction helped. We ask how an agent builds procedures from its
own experience, how those procedures work together on a new task, and
what later uses reveal about their value.

In \method{}, the agent writes and revises memory during training
(Figure~\ref{fig:method}). Before acting, it receives written guidance
from selected entries and current observations. The system logs the
versions the agent saw and how the task ended.

\emph{RQ1. Can an agent write procedures that remain useful on later
tasks?} During \emph{Maturation}, an agent-written procedure can
become a source for another procedure. Our one-pass
control writes each procedure directly from the same episodes under the
same budget. We check which requirements each method preserves, which
procedures reach the agent, and how often it solves unseen tasks.

\emph{RQ2. How should several memory entries guide the same decision?}
MemWeaver retrieves memories with their source
passages~\citep{ye-etal-2026-memweaver}, and XSkill adapts retrieved
experience to the current task~\citep{jiang2026xskill}.
In \emph{Orchestration}, primary entries and current observations guide
the initial plan. A supporting entry can say when a step needs to change
or flag a disagreement. System failures limited our comparison of role
policies on identical memory versions. A separate test would hold the
roles fixed and vary how the same entries are combined.

\emph{RQ3. Does evidence from different situations help predict when a
procedure will be useful again?} Skill-Pro and Memento-Skills use
outcomes to revise stored skills~\citep{mi2026skillpro,zhou2026mementoskills}.
\emph{Valuation} treats repeated positive uses in similar situations as
overlapping evidence about a particular version. Its offline score
accounts separately for the quality of positive uses and for harm.
We propose testing whether it predicts later usefulness better than
reuse counts or the ordinary credit assigned from earlier outcomes.

We evaluate six systems on the same 134 unseen ALFWorld games. With
GLM-5.3, \method{} solves 130 games and MemP solves 128. With Qwen3.8
and frozen GLM-derived memories, \method{} solves 123 and Memento-Skills
solves 122 (Figure~\ref{fig:alfworld-system-results}).
Only the 22-game net gain over No Memory is significant after Holm
correction for the five Qwen3.8 comparisons.
Tasks that require finding and placing two objects account for 11 of those games
(Table~\ref{tab:alfworld-family}).
Separate memory-removal and fixed-role ablations are inconclusive.
In the placement study, the agent received Maturation's procedure on
all 12 unseen games and the one-pass procedure on 10. Both agents solved
all 12 (Section~\ref{sec:ablations}). The procedure's usefulness after
further rounds of learning remains open.

\paragraph{Proposed contributions.}
\begin{itemize}
    \item \textbf{Evidence-Guided Maturation.} Each procedure links to
    the records the agent selected and states when the agent expects it
    to apply. The source records remain available (RQ1).
    \item \textbf{Situation-Adaptive Orchestration.} Role assignment
    determines which entries guide the plan. A separate composition step
    links qualifications to particular instructions, so each decision can
    be tested on the same selected evidence (RQ2).
    \begin{samepage}
    \item \textbf{Transfer-Horizon Valuation.} The score weights the
    quality of a version's positive uses by how much the situations
    differ. Evidence of harm carries a separate penalty (RQ3).
    \par
    \end{samepage}
\end{itemize}

\section{Related Work}
\label{sec:related_work}

\paragraph{Experience formation and applicability (RQ1).}
MemP compares trajectories, abstract scripts, their combination, and retrieval
and update policies for procedural memory~\citep{fang-etal-2026-memp}.
EverMemOS consolidates source-linked memory cells into thematic scenes
\citep{hu-etal-2026-evermemos}, while Nemori combines episodic integration and
prediction-error distillation~\citep{ma2026nemori}. MSCE grounds policies and use
boundaries in evidence~\citep{tang2026msce}; BASM represents applicability,
avoidance, and repair conditions and separately tests boundary prompting and
runtime repair~\citep{lin-etal-2026-imitate}. Source retention, abstraction,
and explicit conditions are established comparison points. \method{}'s narrower
proposal separates source-derived stage labels from the conditions proposed
for each version. Testing its value requires a same-evidence comparison with flat and
one-shot formation, including a condition-aware comparator. The conditions
alone cannot show whether building on earlier records helps.

\paragraph{Selection and joint use (RQ2).}
MemWeaver combines linked facts, induced experience, source identifiers, and
original passages in its retrieval context~\citep{ye-etal-2026-memweaver}.
Memory-R1 trains memory-management and answer agents
\citep{yan-etal-2026-memory}; AgeMem jointly controls short- and long-term
memory~\citep{yu2026agemem}. MemRL learns episodic retrieval utility
\citep{zhang2026memrl}, XSkill adapts retrieved experience
\citep{jiang2026xskill}, and SkillSmith models interactions among co-activated
skills~\citep{wei2026skillsmith}. \method{} studies how experience is expressed after selected identities and exact
versions are fixed. Role interventions
hold the composition rule fixed; composition interventions hold roles fixed.
Candidate quality, context length, record order, and computation must also be
controlled as alternative explanations.

\paragraph{Outcome evidence and revision (RQ3).}
Memento-Skills and Skill-Pro revise external procedures using later outcomes
\citep{zhou2026mementoskills,mi2026skillpro}; ASSAY uses exposure interventions
to estimate skill effects~\citep{wang2026assay}. \method{}'s Valuation proposal asks whether an exact version's diversity of positive
support improves prediction of later reuse beyond counts and ordinary credit
when quality and harm remain separate. The current score is
offline and summarizes version-associated evidence. Observational prediction
does not identify causal contribution under joint exposure, and a score alone
does not qualify a revision for deployment.

\paragraph{Related adaptation and evaluation settings.}
Agent-Pro uses gradient-free prompt optimization and belief calibration
\citep{zhang-etal-2024-agent}; Agentic Reasoning organizes within-episode
reasoning context as a graph~\citep{wu-etal-2025-agentic}. Failure-aware text-agent learning
examines failed actions and task-family outcomes in ALFWorld
\citep{kruengkrai-yoshino-2025-teaching}, while ImplicitMemBench separates
learning, interference, and first-attempt procedural testing
\citep{qin-etal-2026-implicitmembench}. They inform evaluation design, but their
training regimes and budgets differ from our 20-action frozen evaluation.
Appendix~\ref{app:related-comparisons} retains additional comparison targets.

\section{Method}
\label{sec:method}

\method{} addresses the three questions through source-linked
formation (RQ1), post-selection roles and composition (RQ2), and offline
version assessment (RQ3; Figure~\ref{fig:method}). We describe the current
design. The archived ALFWorld outcomes do not establish that every current
relation interface was exercised or improved behavior. Algorithms and
implementation boundaries appear in
Appendix~\ref{app:extended-method}.

\subsection{Problem setting}
\label{sec:problem-setting}
An agent encounters tasks $x_t$ with a goal, observations, and an action
interface. Its actor can receive guidance before acting. Execution yields
a trace $y_t$, task utility $J_t\in[0,1]$, and separately measured costs.
The log identifies the memory versions presented to the actor. Our
implementation supplies textual guidance to a frozen language model.
In ALFWorld, $J_t$ is binary goal completion. Memory and its control policy
can change during formation. We freeze both for evaluation.

The bank $\mathcal B_t$ contains exact versions
$v=(i,r,\ell,c,a,\mathcal S,m)$: identity, revision, derivation stage, content,
proposed applicability, source versions, and usage/review metadata.
The selector seals $\mathcal C_t\subseteq\mathcal B_t$, with at most one
version per stage in the reported configuration. A primary/support role map
$z_t$ determines initial actor guidance:
\begin{equation}
g_t=\mathrm{Compose}(\mathcal C_t,z_t,x_t).
\label{eq:compose}
\end{equation}
Current observations supply authoritative task facts, separately from stored
records. Maturation updates the bank after execution; Orchestration expresses
the sealed set before execution; Valuation reads completed-use logs offline.
The role controller's shaped reward $R_t$ and the offline version score $h_v$
are distinct from evaluation utility $J_t$.

\subsection{Maturation}
\label{sec:maturation}
Maturation lets the agent build its own procedural memory as it works.
After a successful interaction it can write a task record (ST). Once
enough related records accumulate, the agent can select a group of ST
records and consolidate them into an MT procedure. It can do the same
with MT procedures to form an LT procedure, or defer either consolidation.
The source records remain available alongside the new procedure. These
stages describe how a record was formed. Its useful lifetime depends on
what happens on later tasks.

Given a source set $\mathcal S$, the agent proposes both the procedure
$c$ and its conditions of use $a$, or abstains. A deterministic validator
accepts or rejects $(c,a,\mathcal S)$ without rewriting it. The writing
prompt withholds the stage label, and initial bind and transfer scores
are stage-blind means over sources (or $0.5$ without sources). A derived
procedure can therefore propose narrower conditions than its sources.

Eligibility and usage scores determine when consolidation can be attempted.
A successful recovery can supply an ST record. A terminally unsuccessful
recovery chain yields none. Later review can keep, rewrite, retire or
defer an exposed record, committing only against a fresh revision and
usage snapshot. The archived lamp procedure illustrates how an agent
can build on earlier episodes (Figure~\ref{fig:maturation-lineage}).
Algorithms~\ref{alg:form} and~\ref{alg:online} give the execution order.

\subsection{Orchestration}
\label{sec:orchestration}
Nomination and selection precede role assignment. Once exact-version
membership is sealed, the controller assigns primary or support roles without
adding or replacing records. Seven templates cover the nonempty subsets of
ST/MT/LT as primary stages; a template is admissible only when those stages
are occupied. Stage labels enter the role vocabulary but do not determine applicability.

Four pre-action features summarize local dependency, pattern reuse,
generalization need, and recovery need. A disjoint linear bandit selects an
admissible template $z$ using
\begin{equation}
z_t=\arg\max_z\left[\theta_z^\top\phi_t+
\alpha\sqrt{\phi_t^\top A_z^{-1}\phi_t}\right],
\end{equation}
where $\theta_z=A_z^{-1}b_z$. Formation updates the played arm with
$A_z\leftarrow A_z+\phi_t\phi_t^\top$ and
$b_z\leftarrow b_z+R_t\phi_t$; frozen evaluation disables optimism and updates.
The shaped reward combines utility/cost, stage credit, and pre-action alignment
(Appendix~\ref{app:reward}). Hand-set stage weights affect nomination budgets
and credit; they are not attention weights or Composer inputs. Their usefulness
requires separate validation.

The Composer synthesizes a primary path from primary records and current
facts, excluding support records. It then attaches source-grounded relations:
\begin{align}
P_t&=\mathrm{SynthesizePrimary}(\mathcal C_t^{P(z_t)},x_t),\\
\widehat{\mathcal R}_t&=\mathrm{Relate}(P_t,\mathcal C_t,x_t),\\
g_t&=\mathrm{Join}(P_t,\widehat{\mathcal R}_t,E(\mathcal C_t)).
\end{align}
Here $E$ renders each selected source card exactly once; relation notes may
cite a card repeatedly. Each relation records source identities, a target span
(or no target for support detail), an open-vocabulary label, a qualification
flag, and an unresolved flag. A qualification marks a primary instruction that
must not be applied unchanged; an unresolved flag preserves a disagreement.
For each primary span, flags are combined by logical OR, so later notes cannot
erase them. Local notes use one source; global links require multiple sources
and at least two validated note-bearing shards.

The host checks source identity, attachment structure, and duplicate slots.
These checks establish neither semantic correctness nor actor compliance. The
Composer cannot change membership or roles, and this configuration composes
only initial guidance. Figure~\ref{fig:composition-case} is a constructed
example, not a measured effect. Candidate-fixed role interventions and
role-fixed composition interventions test different decisions
(Appendix~\ref{sec:contracts}).

\subsection{Valuation}
\label{sec:valuation}
Valuation summarizes evidence associated with an exact version, independently
of the acting system. For evaluated use $i$, let $\omega_{vi}\in[0,1]$ be a
weight and $\widehat\Delta_{vi}\in[-1,1]$ an estimated impact. With margin
$\kappa$, positive and harmful evidence are
\begin{align}
u_{vi}&=\omega_{vi}[\widehat\Delta_{vi}-\kappa]_+,\\
w_{vi}&=\omega_{vi}[-\widehat\Delta_{vi}-\kappa]_+.
\end{align}
Impact labels are observational unless matched exposure interventions identify
an effect. Define $p_i=u_{vi}/\sum_j u_{vj}$ over positive support and an
outcome-blind similarity matrix $K$ from character-ngram TF--IDF cosine
similarity of situation texts, fitted on source texts only. Its entries lie
in $[0,1]$. For $n_v$ evaluated uses, nonredundant support is
\citep{leinster2012measuring}
\begin{equation}
N_v^{\mathrm{eff}}=\min\{n_v,\max\{1,(p^\top Kp)^{-1}\}\},
\end{equation}
with default $1$ when there is no positive support. This is a diversity index,
not a statistical effective sample size. For
$\Omega_v=\sum_i\omega_{vi}>0$, let
$Q_v^+=\sum_i u_{vi}/\Omega_v$ and
$Q_v^-=\sum_i w_{vi}/\Omega_v$. The score is
\begin{equation}
h_v=\left[1-e^{-(N_v^{\mathrm{eff}}-1)/\tau}\right]Q_v^+
-\lambda Q_v^-.
\end{equation}
The current settings use $\tau=3$, $\lambda=1$, $\kappa=0$, and unit weights.
Identical positive-use situations yield $N_v^{\mathrm{eff}}=1$ and zero
breadth, without erasing harmful evidence. A version without evaluated use
remains unknown rather than receiving a measured zero.

The constructed example in Figure~\ref{fig:valuation-example} illustrates
this behavior. Predictive validity for later reuse remains unestablished. The score
does not update live memory or policies, and cannot explain online success
differences. Role-conditioned scoring and qualified self-correction remain
registered extensions (Appendices~\ref{app:role-valuation}
and~\ref{app:correction}).

\section{Experimental Setup}
\label{sec:setup}

\subsection{Completed ALFWorld evaluation}
\label{sec:environments}

ALFWorld~\citep{shridhar2021alfworld} presents household goals from
ALFRED~\citep{shridhar2020alfred} through textual observations and actions.
Tasks require navigation, object manipulation, and state changes. The official
split contains 3,553 training tasks, 140 seen evaluation tasks, and 134 unseen
tasks across six families (Table~\ref{tab:alfworld}). The current comparison
uses all 134 unseen tasks with a 20-action cap and read-only memory and policy
state. The outcome is binary environment goal completion.

\paragraph{Systems and formation provenance.}
We compare \method{} with the reward-valued episodic memory of
MemRL~\citep{zhang2026memrl} and the read--write skill library of
Memento-Skills~\citep{zhou2026mementoskills}. All three use the same GLM-5.3
actor for evaluation. Their formation protocol draws 300 training tasks,
although the logs do not establish identical training identities. This
cohort includes inherited stores (Appendix~\ref{app:alfworld-details}).

We also evaluate three controls from MemRL's ALFWorld transfer comparison.
All use the same ReAct prompt~\citep{yao2023react} and one demonstration
for the current task family. \textbf{No Memory} uses that demonstration
and the current game history.
\textbf{Standard RAG} retrieves the three most similar training episodes.
\textbf{MemP} retrieves learned procedures with their source
trajectories~\citep{fang-etal-2026-memp}.
We test these controls with GLM-5.3. For transfer to Qwen3.8-27B-FP8,
we evaluate all five baselines. MemRL and Memento-Skills reuse the
frozen stores from their GLM evaluation. Appendix~\ref{app:added-baselines}
gives the formation sources and actor settings.

\paragraph{Outcomes, uncertainty, and cost.}
Every evaluated game remains in the denominator. In the Qwen3.8 transfer,
we resume interrupted \method{} decisions at the same state. Only an
accepted environment action uses a step (Appendix~\ref{app:added-baselines}).
We report success counts and Wilson 95\% intervals. For paired differences,
we resample the same game identities 50,000 times.
We use exact two-sided McNemar tests. Holm correction covers the two
original GLM-5.3 contrasts, the three added GLM-5.3 controls, or all five
Qwen3.8 comparisons. The intervals describe variation across these games.

We report environment actions over all tasks and over successful tasks, and
describe completion by action count using the original 20-step trajectories.
This profile is retrospective; it does not evaluate agents at smaller budgets.
Common-success comparisons are explicitly conditioned on both systems'
outcomes. Calls, tokens, and latency are separate costs; the available
cross-system records do not yet support a common computational-cost claim.

\paragraph{Completed exploratory ablations.}
A separate frozen-bank cohort, denoted R10, compares full \method{} with removal
of the memory mechanism and a fixed-balance role policy. All three variants
use GLM-5.3, the same 134 unseen games, and a 20-action cap. Each scheduled
task--variant cell has one primary attempt; system failures remain in the
denominator. Paired intervals use 10,000 game resamples. Calibration and
outcome-selected recovery attempts remain separate. The cohort has its own
runtime snapshot and full-system reference
(Section~\ref{sec:ablations}; Appendix~\ref{app:r10-ablation}).
Appendix~\ref{app:ablation-details} also reports WebShop interventions
and a SkillEvolBench credit-assignment pilot.

\begin{figure*}[!b]
\centering
\includegraphics[width=\textwidth]{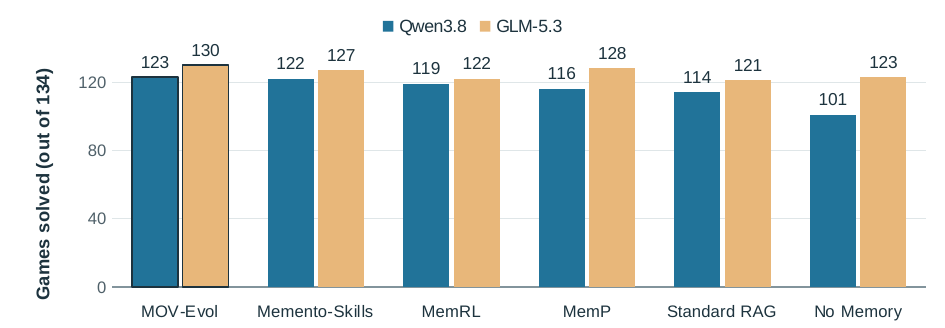}
\caption{Games solved on the 134 unseen ALFWorld tasks. On Qwen3.8,
\method{} solves 22 more games than No Memory (paired 95\% interval,
11--33 games) and one more than Memento-Skills. On GLM-5.3, it solves
two more games than MemP, the closest baseline.}
\label{fig:alfworld-system-results}
\end{figure*}

\paragraph{Remaining mechanism evaluation.}
The Maturation studies trace agent-written procedures into guidance on
unseen games and score the requirements retained during formation (Section~\ref{sec:ablations}). A separate role-policy study
reuses the same selected records in both arms (Appendix~\ref{app:role-followup}).
The remaining controls vary composition at fixed roles and test whether
Valuation predicts later outcomes at matched exposure
(Appendix~\ref{sec:contracts}).

\section{Results}
\label{sec:results}

We compare six systems on the same 134 unseen games under GLM-5.3 and
Qwen3.8-27B-FP8. The Qwen3.8 transfer uses GLM-derived memories, including the
frozen R10 bank for \method{}. The GLM-5.3 system comparison uses its
archived \method{} run. R10 has a separate GLM-5.3 full-system reference (Section~\ref{sec:ablations}).

\subsection{ALFWorld system comparison}

\newcommand{\addedSystemRows}{%
GLM-5.3 & No Memory & 123/134 (91.79\%) & [85.90, 95.35] & 8.27 & 9.23\\%
GLM-5.3 & Standard RAG & 121/134 (90.30\%) & [84.11, 94.24] & 7.88 & 9.06\\%
GLM-5.3 & MemP & 128/134 (95.52\%) & [90.58, 97.93] & 7.96 & 8.50\\%
\midrule%
Qwen3.8 & \method{} & 123/134 (91.79\%) & [85.90, 95.35] & 8.82 & 9.74\\%
Qwen3.8 & MemRL & 119/134 (88.81\%) & [82.35, 93.10] & 8.24 & 9.55\\%
Qwen3.8 & Memento-Skills & 122/134 (91.04\%) & [85.00, 94.80] & 9.17 & 10.14\\%
Qwen3.8 & No Memory & 101/134 (75.37\%) & [67.44, 81.89] & 8.57 & 11.39\\%
Qwen3.8 & Standard RAG & 114/134 (85.07\%) & [78.07, 90.13] & 7.68 & 9.52\\%
Qwen3.8 & MemP & 116/134 (86.57\%) & [79.76, 91.33] & 7.75 & 9.40\\%
}

\begin{table*}[t]
\caption{ALFWorld goal completion on 134 unseen games per system. Intervals
are Wilson 95\% intervals. Mean steps cover successful episodes (succ.) or all
games (all). For Qwen3.8, \method{} uses its frozen GLM-derived R10 bank. Appendix~\ref{app:added-baselines}
gives the memory sources and retry rules.}
\label{tab:alfworld-overall}
\centering
\small
\begin{tabular}{@{}llrrrr@{}}
\toprule
Actor & Method & Unseen success & 95\% CI & Steps (succ.) & Steps (all)\\
\midrule
GLM-5.3 & \method{} & 130/134 (97.01\%) & [92.58, 98.83] & 8.38 & 8.73\\
GLM-5.3 & MemRL & 122/134 (91.04\%) & [85.00, 94.80] & 8.34 & 9.39\\
GLM-5.3 & Memento-Skills & 127/134 (94.78\%) & [89.61, 97.45] & 8.41 & 9.01\\
\addedSystemRows
\bottomrule
\end{tabular}
\end{table*}

\paragraph{Goal completion.}
\method{} has the highest observed count with each actor
(Figure~\ref{fig:alfworld-system-results}, Table~\ref{tab:alfworld-overall}).
With GLM-5.3, it solves 130 games, compared with 128 for MemP, 127 for
Memento-Skills, and 122 for MemRL. The eight-game difference against
MemRL comprises ten games solved only by \method{} and two solved only by
MemRL. Its paired 95\% interval spans two to 15 additional games
(Holm-adjusted $p=0.0771$). Against Memento-Skills the corresponding
counts are four and one (Table~\ref{tab:alfworld-paired}).

With GLM-5.3, No Memory solves 123 games and Standard RAG solves 121.
The smallest adjusted \(p\) among the three additional GLM-5.3 controls
is 0.0674, against Standard RAG (Table~\ref{tab:external-paired}).

\paragraph{Transfer to Qwen3.8.}
With frozen GLM-derived memories, \method{} solves 123 games,
Memento-Skills 122, MemRL 119, MemP 116, and Standard RAG 114. Against
Memento-Skills, eight games are solved only by \method{} and seven only
by Memento-Skills. Against MemRL, the counts are 11 and seven. Both
paired intervals include zero. The clearest difference is against No
Memory, which solves 101 games. \method{} alone solves 29 games and
No Memory alone solves seven, a net gain of 22 (16.42 percentage
points, paired 95\% interval 8.21 to 24.63 points). Only this contrast
clears the five-comparison Holm threshold (adjusted \(p=0.0016\)).
Fourteen of the 123 goals came from 16 interrupted games resumed at
their original states (Appendix~\ref{app:added-baselines}).

\begin{table*}[t]
\caption{Separate R10 exploratory ablations with GLM-5.3 on 134 unseen
ALFWorld games per variant. Task and system failures both remain in the
denominator. Differences compare this cohort's full \method{} with each control;
brackets give registered paired 95\% bootstrap intervals in percentage points
(pp), using 10,000 game resamples.}
\label{tab:r10-ablation}
\centering
\small
\setlength{\tabcolsep}{5pt}
\begin{tabular}{@{}lrrrl@{}}
\toprule
Variant & Success & Task failures & System failures & Full $-$ control (pp)\\
\midrule
Full \method{} & 124/134 (92.54\%) & 7 & 3 & ---\\
No memory mechanism & 118/134 (88.06\%) & 16 & 0 & +4.48 [$-2.24$, +11.19]\\
Fixed-balance roles & 122/134 (91.04\%) & 7 & 5 & +1.49 [$-3.73$, +6.72]\\
\bottomrule
\end{tabular}
\end{table*}

\subsection{Which tasks account for the gain?}
Under Qwen3.8, \method{} and No Memory both solve four of the 17 Pick Two \& Place
games. \method{} alone solves 11, and both miss the remaining two. These 11 games account for half the net gain. The other 11 are spread across all five remaining
families. Memento-Skills also solves 15 of the 17 two-object games and
MemRL solves 16. With GLM-5.3, \method{} and No Memory both solve 16
two-object games. The largest contribution to their seven-game difference
comes from Heat \& Place (23 versus 19), while No Memory solves one more
simple Pick \& Place game (23 versus 22). These retrospective counts
describe where the systems differ. Figure~\ref{fig:alfworld-family-success}
compares the three principal memory systems by family, and
Table~\ref{tab:alfworld-family} gives the counts for all six systems.

\subsection{Completion by action count and residual failures}
Figure~\ref{fig:alfworld-completion-profile} counts games solved within
the first \(k\) recorded actions, with all 134 games in the denominator.
With Qwen3.8, \method{}, MemRL, and Memento-Skills solve 18, 29, and 21
games by action five, and 94, 94, and 86 by action ten. Across the 112
games that both \method{} and MemRL solve, \method{} uses 0.61 more
actions on average. Across the 115 it shares with Memento-Skills, it
uses 0.26 fewer. Successful trajectories therefore give no consistent
speed advantage.

With GLM-5.3 the three systems solve 24, 25, and 27 games by action five,
and 101, 94, and 97 by action ten. Their mean actions on successful
episodes lie between 8.34 and 8.41 (Table~\ref{tab:alfworld-overall}).
These profiles reuse trajectories collected under the 20-action cap.
Counting completions earlier in a trajectory measures neither performance
under a shorter budget nor model-call cost.

\paragraph{Residual search failures.}
Two GLM-5.3 games defeat all three principal memory systems. In one,
\method{} searches for a watch and in the other it searches for a tomato.
Both searches exhaust the action budget before the agent locates its
target (Appendix~\ref{app:alfworld-details}).

\subsection{Procedural memory ablations}
\label{sec:ablations}
\begin{figure*}[!t]
\centering
\includegraphics[width=\textwidth]{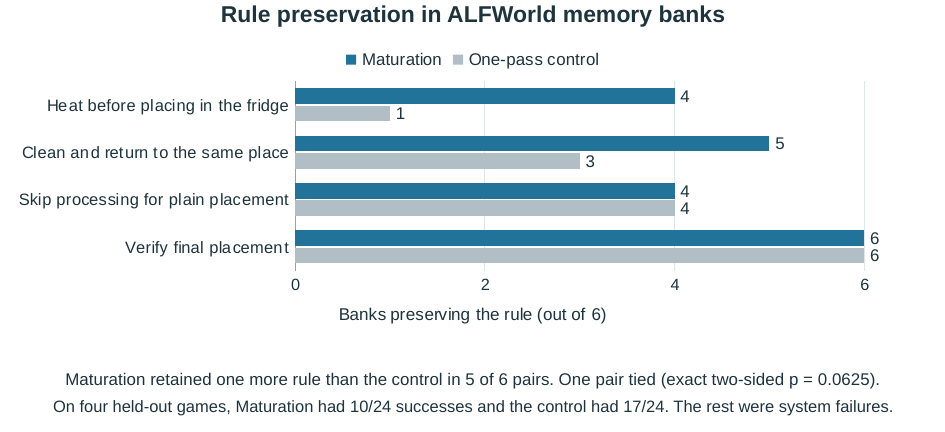}
\caption{Rules retained by Maturation and the one-pass control. Each bar
counts how many of six banks retained the rule. A rule counted when both
GLM-5.3 ratings, blind to how the bank was built, cited explicit support
in its broader procedures. The exact sign-flip test compares four-rule
totals within each pair.}
\label{fig:maturation-ablation}
\end{figure*}

\raggedbottom
Maturation lets an agent build procedures from its own experience for
long-term reuse. The agent chooses which records to combine.

\paragraph{Do the procedures reach later tasks?}
We compared Maturation with a one-pass control. Both used GLM-5.3 and
the same eight ALFWorld episodes to build a memory bank. With Maturation,
the agent could consult its task records when writing four family
procedures, then consult those procedures when writing one placement
procedure for all four families. The control wrote each of the five
procedures directly from the relevant episodes.

We froze both banks. A retrospective check found Maturation's placement
procedure in the actor's guidance on all 12 unseen games across simple
placement, cleaning, heating and cooling. The control's procedure
appeared on 10. Both agents solved all 12. On one heating task, the actor
also cleaned the apple with Maturation and skipped that extra step with
the control. The procedure's contribution to success remains open.

\paragraph{Which rules do the procedures retain?}
For a task that asks for a hot object in the fridge, the procedure must
retain the heating step. We built six new pairs of banks from the same
eight episodes. We put the same eight task records in both banks of each
pair and matched the limits on calls and tokens. For each of four
prespecified rules, we checked whether both blinded ratings found
explicit support in the bank's five broader procedures
(Figure~\ref{fig:maturation-ablation}).

Maturation retained one more rule than the control in five pairs. The
sixth tied (exact two-sided $p=0.0625$). Four of the six Maturation
banks and one of the six control banks retained the heating requirement.
All twelve retained the final placement check. On four other held-out
games, the agent solved 10/24 attempts with Maturation and 17/24 with the
control. System failures interrupted the remaining 14 and seven attempts,
respectively.

\paragraph{Memory access and role assignment.}
On R10's 134 unseen games, full \method{} solves 124, the memory-removal
variant 118, and fixed-balance roles 122 (Table~\ref{tab:r10-ablation}).
Both paired 95\% intervals include zero. Memory removal also disables
the broader mechanism, and the fixed-role variant selects its own records.
The 130/134 in Table~\ref{tab:alfworld-overall} comes from a separate
GLM-5.3 full-system run.

Holding the selected records fixed gave 76 verified successes in 268
scheduled attempts with adaptive roles and 72 in 268 with fixed LT-heavy
roles. System failures interrupted 382 attempts, leaving the benefit of
adaptive roles unresolved (Appendix~\ref{app:role-followup}).

\subsection{WebShop and SkillEvolBench}
\label{sec:cross-benchmark}
On WebShop, selecting memory after the first search raised mean reward by
0.217 on eight development goals. On 64 new goals the difference was
$-0.003$ (paired 95\% interval $[-0.038,+0.032]$;
Appendix~\ref{app:webshop-ablation}).
On SkillEvolBench, both agents solved the third acquisition task without
a recorded read of the selected skill. Only the earlier training rule
credited that skill. Each agent then passed one of three frozen tasks
in the family we tested
(Appendix~\ref{app:skill-credit}).

\section{Conclusion}
\label{sec:conclusion}
\begin{samepage}

Maturation lets an agent build its own procedures. Orchestration brings
them into the current task, and Valuation assesses their later use offline.
On 134 unseen ALFWorld games, \method{} solves 130 with GLM-5.3 and
123 with Qwen3.8. The closest baselines solve 128 (MemP) and 122
(Memento-Skills), respectively. With Qwen3.8, the 22-game gain over
No Memory clears the five-comparison threshold.

A placement procedure the agent wrote through Maturation reached the actor
on new tasks in four families. How long such procedures help as the agent
continues to learn remains open. System failures limit the role-policy
comparison. The effects of composition at fixed roles and the predictive
value of offline Valuation also require further tests.
\par\end{samepage}

\label{acl:body-end}

\clearpage
\flushbottom
\section*{Limitations}
\label{acl:limitations}

We tested text guidance with language-model actors. Other actors would
need an adapter that delivers guidance and logs the versions they receive.
The ALFWorld evaluation covers 134 unseen games, a 20-action cap, and
frozen memory and policies. WebShop and SkillEvolBench provide narrower component tests.
The system comparisons use one formation run per system, and R10 uses
one frozen parent bank. Game-level intervals therefore omit variation
across formation runs. Transfer to other actor architectures, domains,
languages, and longer budgets remains untested.

Within each actor setting, all systems use the same actor model. Their archived
formation histories and controller pipelines are not fully matched, so the
comparison describes the recorded systems without isolating Maturation, role
assignment, or composition effects. The Maturation studies share one
eight-episode source corpus. The six-pair study tests four rules and four
held-out games. The separate 12-game study uses one bank per builder and
both agents solve every game. The guidance logs identify which procedures
reached the actor. To measure long-term utility, we would need to retest
comparable tasks after increasing numbers of intervening learning episodes
and compare outcomes with and without the procedure.
In the matched-candidate role comparison, 382 primary attempts ended in
system failures.
The Qwen3.8 transfer reuses GLM-derived stores. Actor-specific formation
could give a different result. The MemRL and Memento-Skills action calls
allowed 2,048 output tokens on Qwen3.8 and 16,384 in the archived GLM
runs. We introduced \method{}'s Qwen3.8 retry rules after inspecting
interrupted games. Its score includes the extra inference at those states.

The R10 removal contrasts also have intervals including zero. Their different
system-failure counts and broader intervention scope limit mechanism
attribution. The WebShop cohorts use operational configurations and distinct
goals. Revisit feedback changed the reward on only four of 32 goals.
The SkillEvolBench credit comparison uses one procedural family and one
training run per rule. Independent model draws can affect both banks.

Valuation is an offline diagnostic. Its predictive validity for future reuse
remains unestablished. It does not update the acting system or explain the
reported success differences. Constructed examples illustrate its intended
behavior rather than supplying empirical validation.

Action counts do not measure total computational cost. R10 worker times and
WebShop token subtotals cover only their stated measurement scopes; comparable
end-to-end token, call, and latency measurements remain unavailable. Retaining original
experience also does not provide privacy guarantees; published attacks show
that agent memories can expose stored information
\citep{wang-etal-2025-unveiling-privacy}. \method{} has not been evaluated for such
deployment risks.

\section*{AI Assistance Disclosure}
We used generative AI for literature searches, hypothesis and protocol
design, mathematical formulation, coding and review, drafting, translation,
editing, and figure design. The author selected the generated method
illustrations and retains editable reconstructions. Python draws the result
figures from game records and blinded ratings of memory banks. AI coding agents helped run the ALFWorld
controls, reconstruct frozen inputs, recover interrupted decisions, and
replay actions. The ALFWorld simulator supplied the goal labels.
For the supplementary analyses we used AI assistance to reconcile archived
attempts and check tables against WebShop rewards and SkillEvolBench
verifier records. The author takes
responsibility for the text, code, figures, and claims. They will verify
these against primary sources, versioned code, protocols, and experiment
records before submission.

\bibliography{references}
\clearpage
\appendix
\section{Detailed method and implementation boundaries}
\label{app:extended-method}
\paragraph{Design rationale.}
Human-memory research motivates the coexistence of event-specific detail and
shared structure, and their situation-dependent use
\citep{mcclelland1995cls,sekeres2018transformation,tompary2020schematic}.
This motivates a concrete rule: preserve the source alongside
its derivative and distinguish both from current observations. ST, MT, and LT
are engineering stages, not biological stores, retention durations, or fixed
transfer ranges. The analogy supplies no evidence of behavioral benefit.

\subsection{Evidence-guided maturation: stage records, applicability, and lineage}
\label{app:extended-maturation}
\method{} keeps one versioned bank, and a record's stage follows its sources:
\[
\ell(v)=
\begin{cases}
\mathrm{ST}, & \mathcal{S}_v=\emptyset,\\
\mathrm{MT}, & \ell(u)=\mathrm{ST}\ \ \forall u\in\mathcal{S}_v,\\
\mathrm{LT}, & \ell(u)=\mathrm{MT}\ \ \forall u\in\mathcal{S}_v.
\end{cases}
\]
The unsourced ST case is formed from interaction evidence.
Stage depends only on lineage and describes formation history, not semantic
form, storage age, or guaranteed breadth of application. At every stage, the
materializing agent writes selector-facing applicability conditions and
source-grounded guidance. Derived records retain \(\mathcal{S}_v\). Later use
tests whether the proposed applicability is effective. For a
source set \(\mathcal{S}\subseteq\mathcal{B}_t\) the agent returns \((c,a)\) or
abstains, and deterministic validation admits or rejects it,
\(V(c,a,\mathcal{S})\in\{\textsf{accept},\textsf{reject}\}\). Three invariants hold by construction. \(V\) is binary and never rewrites its
input, so an admitted record keeps the \(a\) the agent proposed. The stage
\(\ell\) depends only on \(\mathcal{S}\), and the materialization interface
withholds the stage label. Bind and transfer priors are stage-blind means over
sources,
\(\sigma^{\bullet}_v=\frac{1}{|\mathcal{S}_v|}\sum_{u\in\mathcal{S}_v}\sigma^{\bullet}_u\)
with \(0.5\) for an unsourced record. Together these let an LT record carry a
strictly narrower \(a\) than the MT records it consolidates, since no step widens
\(a\) on the strength of \(\ell\). Thus the stage label does not determine applicability; this does not establish
that the proposed \(a\) is correct.

Eligibility and score-card updates control when consolidation may be
attempted; they do not validate a candidate's applicability.
Appendix~\ref{app:formation-details} gives the update rule and fixed
thresholds, and Appendix~\ref{app:hparams} collects the constants.

Algorithm~\ref{alg:form} is the implemented formation and review order. A completed task supplies a chronology, the authoritative outcome, and observed
action-interface evidence. The ST materializer separates source-run facts from
unverified model rationale. A successful recovery may also yield a record; a
terminally unsuccessful recovery chain yields none. Once the eligibility count
holds, an LLM may select a coherent subset for one MT record or defer. The
count permits an attempt but does not determine promotion. LT formation follows
the same separation one stage up. Existing LT records change only through the review path in
lines~\ref{alg:form-review-start}--\ref{alg:form-review-end}, so consolidation
cannot overwrite them silently, and sources coexist with their derivatives.
Held-out behavior supplies evidence about effective applicability on
prespecified strata. Lineage, stage labels, and proposed applicability do not
supply that evidence.

\begin{algorithm*}[t]
\caption{Progressive formation and event-logged review.}
\label{alg:form}
\begin{algorithmic}[1]
\Require bank \(\mathcal{B}\), trajectory evidence \(e\), outcome \(y\)
\Ensure updated bank
\If{recovery terminates without success}
  \State \Return \(\mathcal{B}\) \Comment{no executable failure-derived ST}
\EndIf
\State \(\mathcal S\leftarrow\emptyset\)
\State \((c,a)\) or abstain \(\leftarrow\mathrm{Materialize}_{\mathrm{ST}}(e,y)\)
\If{not abstain and \(V(c,a,\mathcal{S})=\textsf{accept}\)}
  \State insert ST record; add it to the MT candidate pool
\EndIf
\If{pool meets the eligibility count}
  \State \(\mathcal{S}\) or defer \(\leftarrow\) LLM grouping of the pool
  \If{\(\mathcal{S}\) is committed}
    \State \((c,a)\) or abstain \(\leftarrow\mathrm{Materialize}_{\mathrm{MT}}(\mathcal{S})\)
    \If{not abstain and \(V(c,a,\mathcal{S})=\textsf{accept}\)}
      \State insert MT record; keep sources available
    \EndIf
  \EndIf
\EndIf
\State analogously form LT from eligible MT records
\For{each exposed record \(v\)} \label{alg:form-review-start}
  \State \((\mathrm{rel},\mathrm{eff})\leftarrow\) structured judgment on \((v,e,y)\)
  \State commit \(\{\textsf{keep},\textsf{rewrite},\textsf{retire},\textsf{defer}\}\)
         iff revision and usage snapshot are current
\EndFor \label{alg:form-review-end}
\State \Return updated bank
\end{algorithmic}
\end{algorithm*}

\begin{figure*}[t]
\centering
\includegraphics[width=5.9in]{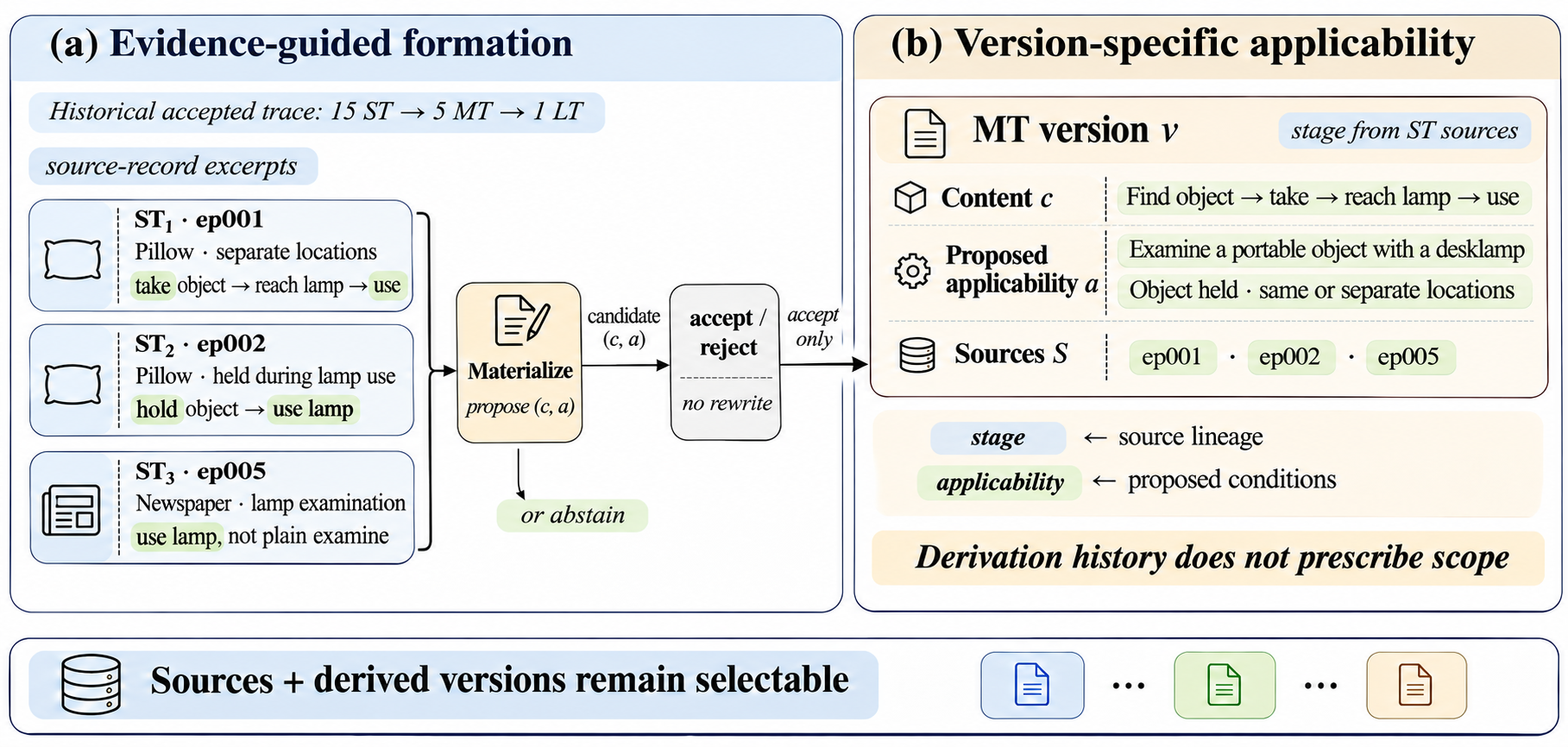}
\caption{A representative Maturation branch, with paraphrases of three
retained ST records and their MT derivative from an archived ALFWorld
training bank.
The materializer proposes content \(c\) and applicability \(a\), or abstains;
binary validation admits or rejects without rewriting. Stage follows source
lineage, while applicability expresses proposed use conditions, not validated
transfer. The historical \(15\,\mathrm{ST}\to5\,\mathrm{MT}\to1\,\mathrm{LT}\)
strip separately summarizes the audited initial formation trace. The worked
example describes a retained MT revision, without asserting that its text is
the unchanged initial payload. Sources and derivatives remain selectable.}
\label{fig:maturation-lineage}
\end{figure*}

Figure~\ref{fig:maturation-lineage} illustrates this source-linked formation
process through a representative retained-record example.

\subsection{Situation-adaptive orchestration: post-selection role control}
\label{app:extended-orchestration}
Selection runs in two passes,
\(\widetilde{\mathcal{C}}_t=\mathrm{Nominate}(\mathcal{B}_t,x_t)\) and
\(\mathcal{C}_t=\mathrm{Select}(\widetilde{\mathcal{C}}_t,x_t)\), subject to at
most one version per stage; the Composer rejects a sealed set that violates it.
The constraint binds the sealed set rather than the pool, and the reported
configuration pins nomination to one revision per stage, so membership is fixed
before any role decision. Orchestration then maps the sealed records to primary
guidance and a relation structure; \(z_t\) is the only independently intervened
control in the planned role contrast, not the entirety of the composition.

\paragraph{Role templates.}
\(\mathcal{Z}\) has seven elements, indexed by the subset of stages holding
primary roles: \emph{balanced}, three single-stage-primary, and three
pair-stage-primary templates. Each template has two distinct objects. The \emph{role map} \(z:\mathcal{C}_t\to\{\mathrm{P},\mathrm{S}\}\) has
\(z(v)=\mathrm{P}\) iff \(\ell(v)\in\mathrm{Pri}(z)\); it is the only object the
Composer sees and what the planned intervention varies. The \emph{reliance weight vector} \(w_z\in\Delta^{2}\) is hand-set, is not
determined by \(z\), and never reaches the Composer. It controls per-stage
nomination, prompt-budget share before sealing, and the credit split. These
weights encode assumed relative reliance that the system does not verify
(Appendix~\ref{app:hparams}). A template is admissible when
its primary stages are occupied,
\(\mathcal{Z}(\mathcal{C}_t)=\{z:\mathrm{Pri}(z)\subseteq\ell(\mathcal{C}_t)\}\),
which is nonempty whenever \(\mathcal{C}_t\) is, and the chosen map is sealed for
the episode.

\paragraph{Context and role policy.}
The current policy uses four pre-action situation features: local dependency,
pattern reuse, generalization need, and recovery need. A disjoint linear
contextual bandit maintains one ridge estimator for each admissible role
template~\citep{li2010contextual}:
\[
z_t=\operatorname*{arg\,max}_{z\in\mathcal Z(\mathcal C_t)}
\left[\theta_z^\top\phi_t+
\alpha\sqrt{\phi_t^\top A_z^{-1}\phi_t}\right],
\]
Here $\theta_z=A_z^{-1}b_z$.
During formation, only the played arm is updated:
\(A_{z_t}\leftarrow A_{z_t}+\phi_t\phi_t^\top\) and
\(b_{z_t}\leftarrow b_{z_t}+R_t\phi_t\).
At frozen evaluation, the optimism term and updates are disabled.
This is a one-decision-per-task learning rule; it does not model delayed
effects through the evolving bank. We establish no stationary-bandit or regret
bound. Initialization, feature variants, and cold-arm sampling are in
Appendix~\ref{app:role-policy-details}.

\paragraph{Shaped reward.}
The online update uses \(R_t\neq J_t\), a hand-set composite of utility--cost,
per-stage credit, and pre-action alignment; Appendix~\ref{app:reward} gives the
full formula and a worked trace. The alignment term rewards agreement with the
pre-action state scorer without consulting the outcome, and the credit path
reads \(\ell\) through \(w_{z_t}\), unlike \(h_v\) below.

\paragraph{Host constraints.}
An inadmissible \(z\) is rejected before any composition call, and every selected
record has one entry in the exact-source index \(E(\mathcal C_t)\):
\(|\{e\in E(\mathcal C_t):\mathrm{src}(e)=v\}|=1\) for every
\(v\in\mathcal{C}_t\). Guidance and relations may cite that entry; the
exactly-once constraint applies to the index, not to citation frequency. Hence
\(\mathrm{Compose}(\mathcal{C}_t,z,x_t)\) and
\(\mathrm{Compose}(\mathcal{C}_t,z',x_t)\) hold membership, content, and
revisions fixed by construction, as required by the planned intervention. Primary records control the main path.
Each supporting record must yield one separately attributed incremental
contribution. The template changes an external role assignment, not an
attention weight; the bandit never emits an environment action.

\paragraph{Primary synthesis and relation-grounded coordination.}
After selection the system seals the exact experience identities and revisions,
their roles, their materials, and provenance hashes. The Composer has no selection
action and cannot add, omit, reselect, activate conditionally, promote, demote,
or reassign a record. It synthesizes a primary decision backbone from the
primary-role records and current-task evidence, excluding support records,
\[
P_t=\mathrm{SynthesizePrimary}\bigl(\mathcal{C}_t^{\mathrm{P}(z_t)},x_t\bigr).
\]
The synthesis is instructed to keep each governing decision together with the
conditions, corrections, stops, and transitions that can change its effect.
Preserving decision-changing meaning is a generation objective; the host checks
provenance and structure rather than judging whether that objective is achieved.

The Composer then generates relation hypotheses around that backbone and joins
them with the exact evidence index:
\begin{align*}
\widehat{\mathcal R}_t&=\mathrm{Relate}(P_t,\mathcal{C}_t,x_t),\\
g_t&=\mathrm{Join}\bigl(P_t,\widehat{\mathcal R}_t,E(\mathcal{C}_t)\bigr).
\end{align*}
The actor-visible artifact has three parts: primary guidance as a sequence of
spans, relations among the experiences grounded in those spans, and every exact
source card in sealed order.
Primary synthesis supplies the decision path; relations locate complementary,
qualifying, and unresolved material with respect to that path; the evidence
index preserves inspection of the underlying records. A relation is
\(\rho=(E_\rho,\mathrm{tgt}(\rho),\mathrm{lab}(\rho),\gamma_\rho,\mu_\rho)\),
where \(E_\rho\) cites material from a selected record,
\(\mathrm{tgt}(\rho)\in P_t\cup\{\emptyset\}\) is the targeted primary span or
the null target, \(\mathrm{lab}(\rho)\) is open-vocabulary rather than a fixed
taxonomy, \(\gamma_\rho\) marks that the targeted claim must not be applied
unchanged, and \(\mu_\rho\) marks a relation the cited evidence does not settle. A local relation is grounded in one source. A global link must join at least
two distinct selected sources. The structure therefore identifies its sources
explicitly. The generic relation
interface can represent more sources than the one-revision-per-stage
configuration used in the role-policy formulation.

Conflict, redundancy, and complementarity are readings of these fields rather
than separate subsystems: a conflict has \(\mu_\rho=1\); a complementary
contribution either qualifies a primary claim (\(\gamma_\rho=1\)) or supplies a
detail the primary path omits (\(\mathrm{tgt}(\rho)=\emptyset\)), and a guard requires a target to keep these cases distinct. Duplicate
member-and-target slots are rejected. A global link may not restate a
single-source relation. These structural checks cannot establish
that differently worded relations are semantically nonredundant. Conflicts and qualifications must remain visible, whereas a duplicate supplies
no additional guidance. The flags affect integration by aggregating through a
join at each primary span,
\(\gamma(p)=\bigvee_{\rho:\mathrm{tgt}(\rho)=p}\gamma_\rho\) and
\(\mu(p)=\bigvee_{\rho:\mathrm{tgt}(\rho)=p}\mu_\rho\). Because a join is monotone, a later or more global relation can add a guard or
an unresolved mark but cannot clear one. Orchestration can therefore surface
and qualify a conflict but cannot resolve it by omission. Absent or unlinked material is non-evidence rather than falsity.
The host enforces these interface properties. They constrain what the artifact
may assert without establishing its effect on behavior.

\begin{figure*}[t]
\centering
\includegraphics[width=5.9in]{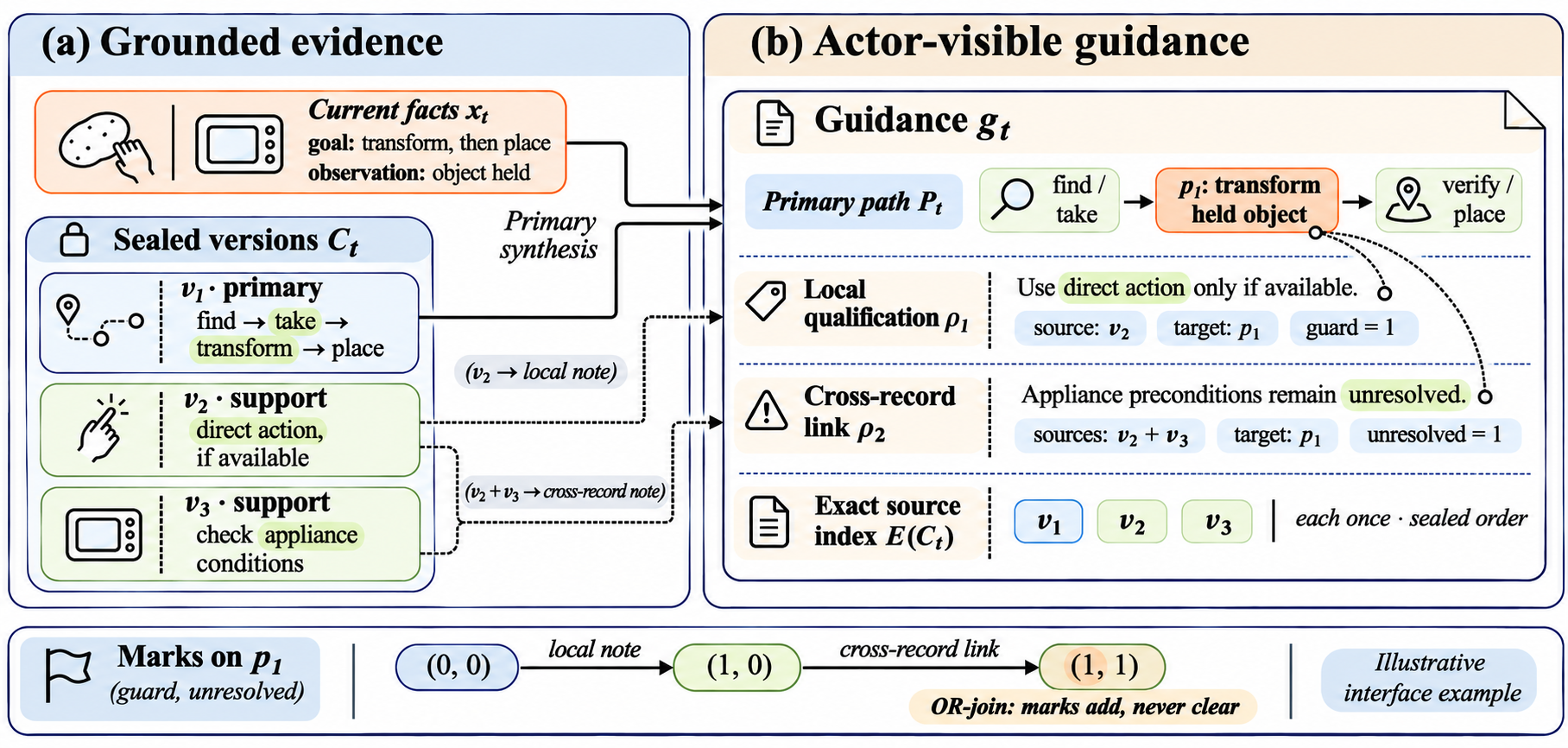}
\caption{Orchestration for one illustrative task. With \(v_1\) assigned primary
and \(v_2,v_3\) supporting roles, \(v_1\) and authoritative current facts
\(x_t\) form primary span \(p_1\). A local note cites \(v_2\); a cross-record
link cites both \(v_2\) and \(v_3\). Both explicitly target \(p_1\), whose
guard and unresolved marks aggregate by monotone OR-joins without clearing
either; the exact-source index in \(g_t\) retains each source once. This
constructed schematic specifies the implemented interface, not a recorded
relation artifact or demonstrated behavioral benefit.}
\label{fig:composition-case}
\end{figure*}

Figure~\ref{fig:composition-case} illustrates these semantics for one constructed
task. Composition runs in a fixed order (Appendix~\ref{app:compose}): primary synthesis,
a zero-call host index, one local note call per selected outer shard, and a global link call only when at least two note-bearing shards validate. Known
local failures degrade one shard; known global failures degrade links. Source,
synthesis, host, and integrity failures fail closed. The current implementation
composes initial guidance only; it rejects recomposition. Records at any stage may retain facts, procedures, exceptions, or broader
regularities supported by their sources. Applicability conditions, rather than
stage labels, tell the selector when to consider them. Within task evidence,
observations may establish episode facts. Actor-authored interpretations remain
a revisable task model rather than proof.

\subsection{Transfer-horizon valuation}
\label{app:extended-valuation}
Valuation summarizes evidence about the reuse of an exact version; it does
not itself decide whether that version survives. For use \(i\) of version
\(v\), let \(\omega_{vi}\in[0,1]\) denote applicability weight,
\(\widehat{\Delta}_{vi}\in[-1,1]\) its signed impact estimate, and
\(\kappa\) a fixed confidence margin. Positive and harmful evidence are
\[
u_{vi}=\omega_{vi}[\widehat{\Delta}_{vi}-\kappa]_+,\qquad
w_{vi}=\omega_{vi}[-\widehat{\Delta}_{vi}-\kappa]_+ .
\]
Let \(p_{vi}=u_{vi}/\sum_j u_{vj}\), and let \(K_v\) be a fixed, outcome-blind
situation-similarity matrix with entries in \([0,1]\). Redundant positive
observations are discounted by the similarity-sensitive effective support
\citep{leinster2012measuring}
\[
N^{\mathrm{eff}}_v=\min\Bigl(n_v,\;\max\bigl(1,\;(p_v^\top K_v p_v)^{-1}\bigr)\Bigr),
\]
with \(N^{\mathrm{eff}}_v=1\) when no positive evidence exists. \(K_v\) is a
character \(n\)-gram TF--IDF cosine kernel over the situation texts, fitted over
source texts only and blind to outcomes. With \(\Omega_v=\sum_i\omega_{vi}>0\),
write \(Q_v^+=\sum_i u_{vi}/\Omega_v\) and
\(Q_v^-=\sum_i w_{vi}/\Omega_v\); the score is
\[
h_v=\bigl(1-e^{-(N^{\mathrm{eff}}_v-1)/\tau}\bigr)Q_v^+-\lambda Q_v^- ,
\]
with \(\tau=3\), \(\lambda=1\), and \(\kappa=0\) in the reported configuration.
This factorization distinguishes the score from a success count. Similar
positive uses contribute less breadth than dissimilar ones, and harmful
transfer is penalized separately rather than offset against successes. Because \(Q_v^+\) and
\(Q_v^-\) are both applicability-weighted means in \([0,1]\), \(\lambda\) is a
unitless relative price.

\begin{figure*}[t]
\centering
\includegraphics[width=5.9in]{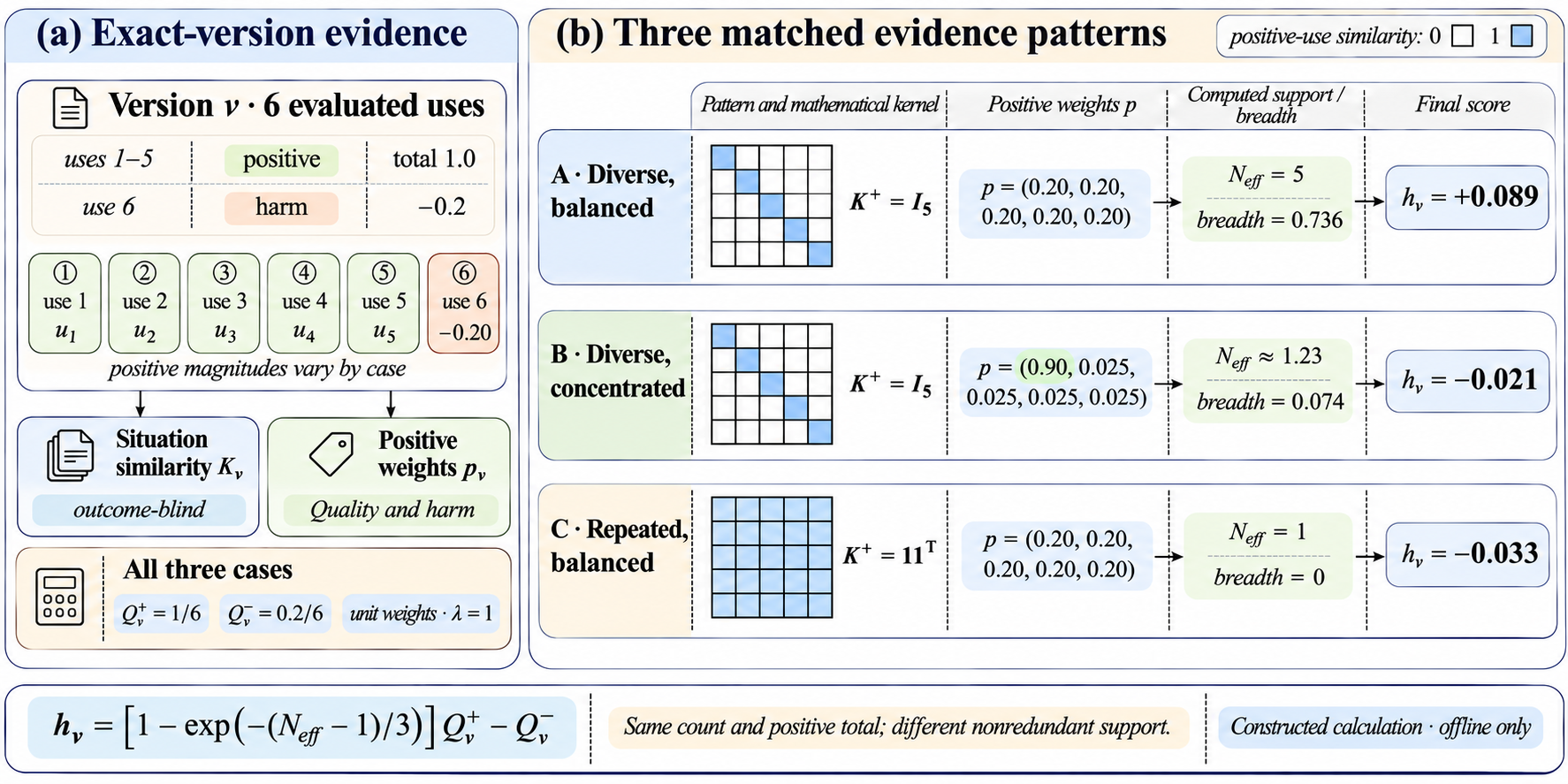}
\caption{Transfer-horizon valuation for one exact version, illustrated by
three constructed evidence patterns. Each has six evaluated uses: five positive
impacts totaling \(1\) and one harmful impact of \(-0.2\). With unit weights,
\(\kappa=0\), \(\tau=3\), and \(\lambda=1\), all share
\(Q_v^+=1/6\) and \(Q_v^-=0.2/6\). The displayed \(K^+\) is the
positive-use block of the outcome-blind similarity matrix; the harmful use has
zero positive weight. Diverse balanced, diverse concentrated, and identical
balanced uses yield effective support \(5\), \(1.23\), and \(1\), respectively,
and scores \(0.089\), \(-0.021\), and \(-0.033\). These are formula examples,
not bank results or causal estimates. Unknown evidence is not zero; valuation
remains an offline diagnostic with no live writeback.}
\label{fig:valuation-example}
\end{figure*}

Two properties distinguish \(N^{\mathrm{eff}}_v\) from an effective sample
size. It is a diversity index of \(p_v\): at \(K_v=I\), it reduces to inverse
Simpson, \((p_v^\top p_v)^{-1}\). It is also invariant to a common rescaling of
\(u_v\).
Hence five dissimilar uses with evenly spread evidence give
\(N^{\mathrm{eff}}_v=5\) and breadth \(0.74\), whereas the same total evidence
concentrated on one use gives \(N^{\mathrm{eff}}_v\approx1.23\) and breadth
\(0.07\): a record that transfers strongly to one situation and weakly to several
others scores below one that transfers moderately to all. Both properties constrain interpretation of the stated objective and expose a
boundary case. Because the breadth factor is
\(1-e^{-(N^{\mathrm{eff}}_v-1)/\tau}\), a version with a single positive use or mutually identical positive uses has \(N^{\mathrm{eff}}_v=1\),
breadth \(0\), and \(h_v=-\lambda Q_v^-\) exactly, so one strong success is worth
no more than a neutral one. Positive uses contribute no breadth until at least two dissimilar positive uses
support the version. A score of zero is not evidence that a revision lacks
value. Figure~\ref{fig:valuation-example} contrasts these
evidence patterns visually.

The system does not minimize \(h_v\) at run time; the score is diagnostic and
has no corresponding loss. The reported configuration simplifies two inputs:
\(\omega_{vi}=1\), so \(\Omega_v\) counts evaluated uses, and no margin applies.
Here \(\widehat{\Delta}_{vi}\) is a version-associated impact label, not an
interventional effect. The interface's per-use applicability weight and its
neutral \(0.5\) default for unobserved applicability are unexercised. With no evaluated use the score remains unknown, and online
writeback would require a held-out, fixed-candidate exact-version intervention
showing predictive value beyond source count, textual abstraction, and ordinary
credit.

As implemented, \(h_v\) pools uses across roles and does not read the role
label directly. Its value can nevertheless change when role assignment changes
exposure or outcomes. A role-conditioned analysis would instead ask
whether a record serves better as a decision path or as a qualifier. The
registered decomposition \(h_v(\mathrm{P})\), \(h_v(\mathrm{S})\), and
\(\Delta_v\), together with its matched-exposure requirements, is given in
Appendix~\ref{app:role-valuation}; it is unimplemented and has not been reported for any bank.

\paragraph{The implemented review path.}
Lines~\ref{alg:form-review-start}--\ref{alg:form-review-end} combine outcome and
trajectory evidence with a structured LLM behavioral-relevance judgment and route
selected or injected records through an event-logged
\emph{keep}/\emph{rewrite}/\emph{retire}/\emph{defer} lifecycle. For each exposed
record the judgment factorizes relation (\emph{caused}, \emph{not followed},
\emph{unrelated}, \emph{unclear}) from effect (\emph{helped}, \emph{hurt},
\emph{neutral}, \emph{unclear}); these natural-language judgments are fallible. A task outcome alone cannot
authorize a semantic update when the judgment is missing, incoherent, or does
not implicate the record. Reward and usage evidence are written immediately. Semantic review may be
prepared asynchronously on a fresh window, but it commits only if the reviewed
revision and usage snapshot remain current. This path does not yet estimate an identifiable exact-version
marginal effect, preserve every proposed rewrite as a shadow successor, or accept
revisions through a disjoint predecessor--successor--null comparison. A rewrite event therefore shows that maintenance executed without establishing
that the revision repaired behavior.

\paragraph{Paper-target self-correction extension.}
The registered extension is a proposed design, not a capability: an exact-version
ledger isolated from legacy layer priors, a calibrated relation/effect proxy, and
a shadow successor accepted only under disjoint repair, retention, and new-harm
bounds on tasks held apart from the online evidence stream
(Appendix~\ref{app:correction}).

\begin{table*}[t]
\caption{Method implementation and evidence status. An implemented interface
does not establish coverage in the archived benchmark cohorts or task benefit.}
\label{tab:status}
\centering
\small
\begin{tabular}{lll}
\toprule
Mechanism & Status & Execution or evidence\\
\midrule
Source-linked ST/MT/LT formation with lineage & implemented & every task (Alg.~\ref{alg:form})\\
Bounded selection, one revision per stage & implemented & before composition\\
Seven role templates and admissibility filter & implemented & every task\\
Contextual role policy and shaped reward \(R_t\) & implemented & every task\\
Exactly-once rendering, initial-only composition & implemented & every task (App.~\ref{app:online})\\
Span-grounded relation structure with flag joins & implemented, no telemetry & no recorded artifact\\
Version review (keep/rewrite/retire/defer) & precursor & after exposed tasks\\
Transfer-horizon score \(h_v\) & implemented, diagnostic & offline report script\\
Role-conditioned \(h_v(P),h_v(S),\Delta_v\) & registered & not implemented\\
Shadow successor with repair/retention/harm gates & registered & not implemented\\
\bottomrule
\end{tabular}
\end{table*}

\paragraph{Cost accounting.}
Appendix~\ref{app:online} gives the implemented episode order; the registered
recomposition branch is absent because the active Composer rejects
\texttt{composition\_mode}=\texttt{recompose}. The planned evaluation counts every model call in recall, selection, situation
scoring, acting, progress judgment, recovery, materialization, consolidation,
and maintenance, including retries and failed calls. It reports action steps,
tokens, wall time, storage, and update cost separately from task utility.

\section{Registered mechanism contrasts}
\label{sec:common-protocol}
\label{sec:contracts}

The archived system comparisons and exploratory pipeline removals cannot
determine which \method{} decision helps.
Table~\ref{tab:contracts} separates the existing registered controls into
formation, role assignment, composition, and offline valuation. In particular,
a role intervention holds the composition rule fixed; a composition intervention
holds the assigned roles fixed. Neither can be substituted for the other.

\begin{table*}[t]
\caption{Registered mechanism contrasts; no confirmatory outcomes are reported
here. Fixed inputs apply at the intervention boundary. Later guidance and
behavior are outcomes that may change.}
\label{tab:contracts}
\centering
\small
\begin{tabular}{@{}>{\raggedright\arraybackslash}p{1.7cm}>{\raggedright\arraybackslash}p{3.5cm}>{\raggedright\arraybackslash}p{3.6cm}>{\raggedright\arraybackslash}p{3.4cm}@{}}
\toprule
Decision & Held fixed & Intervention & Readout\\
\midrule
Maturation & Source evidence, actor, formation budget &
Maturation vs.\ flat, same-evidence one-shot, or single-source formation &
Held-out reuse, exception retention, harmful transfer\\
Role assignment & Episode prefix, exact candidates, selector output, composition rule, actor, budget &
Forced role map; learned versus fixed policy &
Behavior change, situation--role interaction, task utility\\
Composition & Exact candidates and cards, roles, primary guidance, actor, budget &
No relation notes; local notes only; local plus global links &
Relation fidelity, behavior, utility, deadline failures\\
Valuation & Exact version, task prefix, other candidates, actor, exposure and budget controls &
Version exposure by withholding or masking &
Held-out effect prediction beyond counts and ordinary credit\\
\bottomrule
\end{tabular}
\end{table*}

\paragraph{Measurement and failure rules.}
\label{sec:measurements}
A prompt change alone is insufficient evidence of useful orchestration.
Candidate coverage, role fidelity, source identity, and exactly-once card
rendering check the intervention; behavior and task utility test its value.
The global-link contrast requires at least two validated note-bearing shards,
with a separate intention-to-treat report retaining timeout, degraded, and
not-admitted cases. Historical failed calibration attempts remain outside the
confirmatory results; they are not counted as evidence that a mechanism helps
or harms.

The transfer-horizon score is evaluated against source counts, textual
abstraction, and ordinary credit. Role-conditioned valuation additionally
requires matched effective support or the common-breadth comparison in
Appendix~\ref{app:role-valuation}; observational logs alone supply neither.
Section~\ref{sec:ablations} reports the bank comparisons and
Appendix~\ref{app:role-followup} gives the fixed-candidate role outcomes.
The broader cost-matched, multi-seed system evaluation in
Appendix~\ref{app:registered-systems} remains prospective.

\subsection{Registered benchmark extensions}

\begin{figure*}[t]
\centering
\includegraphics[width=5.9in]{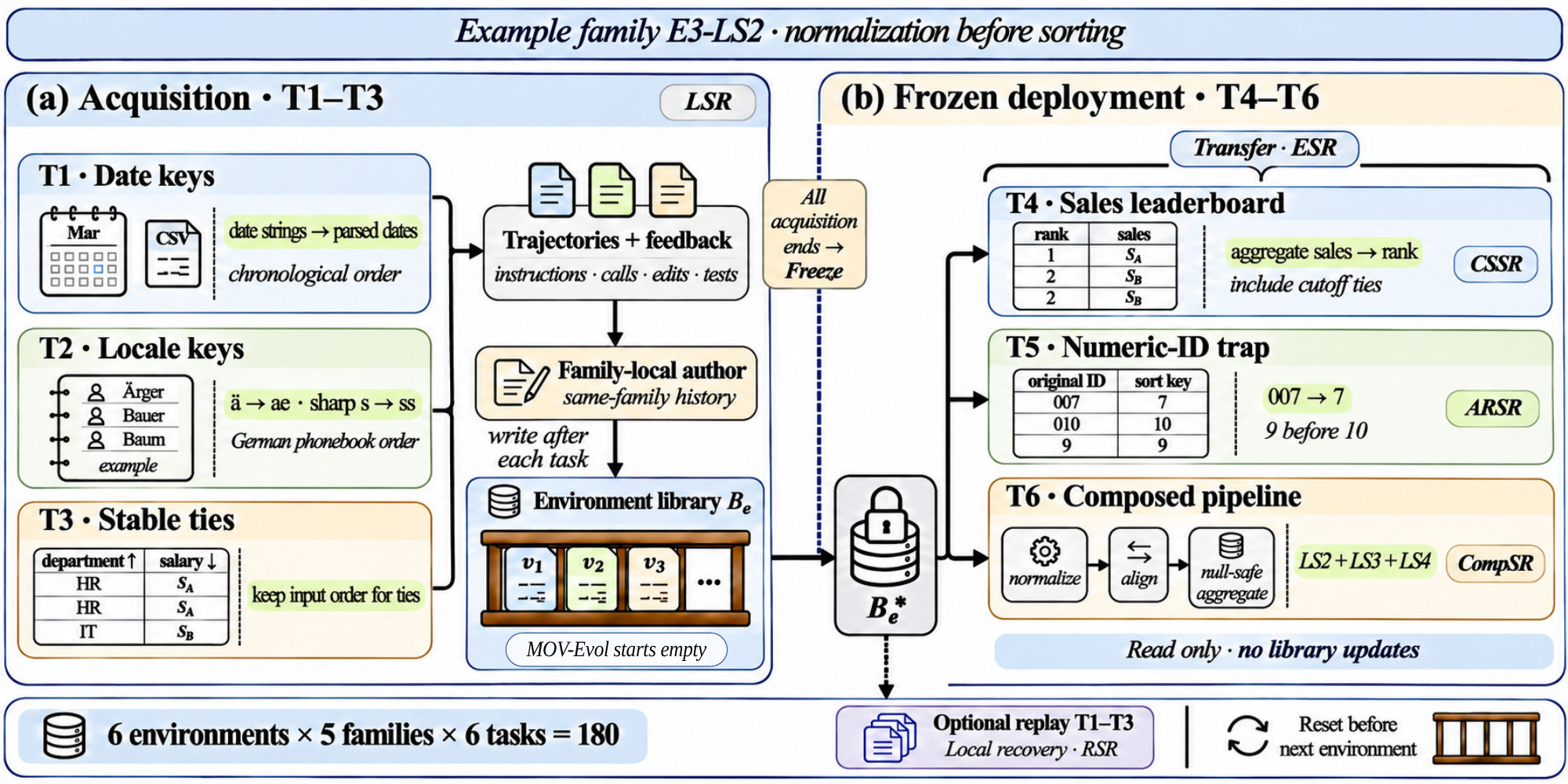}
\caption{The SkillEvolBench lifecycle, populated with paraphrased task
requirements from family E3-LS2 (normalization before sorting). T1--T3 expose
date, locale, and stable-tie requirements; T4--T6 test context-shifted ranking,
an adversarial numeric-ID trap, and composition with key alignment and null-safe
aggregation. Family-local authoring uses acquisition evidence to update the
environment library. \method{} starts empty; all acquisition ends before the
library is frozen for deployment and optional replay. Replay measures local
recovery separately from transfer, and each environment starts afresh.
Miniature records are schematic examples, not benchmark outputs or completed
\method{} results.}
\label{fig:skillevolbench-protocol}
\end{figure*}

SkillEvolBench~\citep{lei2026skillevolbench} separates acquisition on T1--T3
from frozen deployment on T4--T6 within each procedural family. Its context-shift,
adversarial, and composition tasks test reuse beyond the source episodes;
optional replay measures local recovery separately.
Figure~\ref{fig:skillevolbench-protocol} shows the lifecycle. WebShop
\citep{yao2023webshop} adds graded shopping outcomes under a distinct registered
formation and evaluation protocol. Full task roles, baseline conditions,
freeze/reset rules, and budgets are retained in
Appendix~\ref{app:benchmark-extensions}. Neither benchmark contributes an
admitted main-table outcome in this draft.
The WebShop interventions (Appendix~\ref{app:webshop-ablation}) and
the single-family SkillEvolBench credit pilot
(Appendix~\ref{app:skill-credit}) use separate protocols.

\section{Reward construction}
\label{app:reward}

This appendix gives the full shaped reward summarized in \S\ref{sec:orchestration}.
The generic controller adapter uses a task proxy \(\widehat J_t\) and a scalar cost \(\widehat c_t\); these are distinct from the benchmark utility \(J_t\) and cost vector \(c_t\). The scalar that updates \(b_{z_t}\) differs from \(J_t\). It combines cost and
per-stage credit in four steps. Let \(\Pi\) clip to
\([0,1]\), let \(\mathcal{E}_t\subseteq\mathcal{L}\) be the exposed stages, and
write \(\mathbf{1}_{\mathrm{val}},\mathbf{1}_{\mathrm{ok}},\mathbf{1}_{\mathrm{art}}\)
for a passing validator, a success status, and a materialized artifact.
\begingroup
\allowdisplaybreaks[1]
\begin{align}
\widehat J_t&=0.75\,\mathbf{1}_{\mathrm{val}}+0.15\,\mathbf{1}_{\mathrm{ok}}
+0.10\,\mathbf{1}_{\mathrm{art}},\notag\\
\widehat c_t&=0.7\min\!\Bigl(\tfrac{n^{\mathrm{tok}}_t}{150000},1\Bigr)
+0.3\min\!\Bigl(\tfrac{n^{\mathrm{call}}_t}{20},1\Bigr),
\label{eq:rw-base}\\[2pt]
G_t&=\Pi\bigl(0.70\,\widehat J_t+0.25\,s_t-0.05\,\widehat c_t\bigr),\notag\\
\tilde{w}_{t\ell}&=\frac{w_{z_t}(\ell)\,e_{t\ell}}
{\sum_{\ell'\in\mathcal{E}_t}w_{z_t}(\ell')\,e_{t\ell'}},\notag\\
L_t&=\!\!\sum_{\ell\in\mathcal{E}_t}\!\!\tilde{w}_{t\ell}\,r_{t\ell},
\label{eq:rw-task}\\[2pt]
a_t&=\Pi\Bigl(\cos\bigl(w_{z_t},q_t\bigr)\notag\\
&\quad-0.35\!\!\sum_{\substack{\ell\notin\mathcal{E}_t\\ q_{t\ell}\ge0.20}}\!\!q_{t\ell}
-0.12\!\!\sum_{\substack{\ell\in\mathcal{E}_t\\ q_{t\ell}<0.16}}\!\!w_{z_t}(\ell)\Bigr),
\label{eq:rw-attrib}\\[2pt]
R_t&=\Pi\Bigl((1-\beta)\,G_t\notag\\
&\qquad+\beta\,\Pi\bigl(0.65\,L_t+0.35\,a_t\bigr)\Bigr),
\label{eq:rw-final}
\end{align}
\endgroup
Here $\beta=0.2$, \(s_t\in[0,1]\) is a segment-progress score, \(r_{t\ell}\in[0,1]\) a
per-stage quality score from a judgment pass, \(e_{t\ell}\in\{1,0.5\}\) an
exposure weight for a fully rendered record versus a summary card, and
\(q_t\in\Delta^{2}\) the pre-action state scores renormalized over stages. When
no stage is exposed \(L_t=G_t\), and when no judgment is available
\(R_t=G_t\). Every coefficient is hand-set; none is tuned against a held-out
split.

Table~\ref{tab:reward-trace} gives a constructed arithmetic example. The generic
proxy is 0.9, but the template leans on LT and MT while the situation asks for
ST, and the unexposed ST stage triggers the \(0.35\) penalty in \(a_t\). The shaped reward is below the task term.

\begin{table*}[t]
\caption{A constructed controller-reward example with \(z_t=\textrm{LT+MT-primary}\),
\(q_t=(0.05,0.25,0.70)\) over \((\mathrm{LT},\mathrm{MT},\mathrm{ST})\), ST
unexposed, \(n^{\mathrm{tok}}_t=60000\), \(n^{\mathrm{call}}_t=10\).}
\label{tab:reward-trace}
\begin{center}
\begin{tabular}{llr}
\toprule
Term & Substitution & Value\\
\midrule
\(\widehat J_t\) & \(0.75+0.15+0\) & \(0.900\)\\
\(\widehat c_t\) & \(0.7(0.40)+0.3(0.50)\) & \(0.430\)\\
\(G_t\) & \(0.70(0.900)+0.25(0.600)-0.05(0.430)\) & \(0.759\)\\
\(\tilde{w}_t\) & \((0.50,0.40)/0.90\) & \((0.556,0.444)\)\\
\(L_t\) & \(0.556(0.55)+0.444(0.80)\) & \(0.661\)\\
\(a_t\) & \(0.404-0.35(0.70)-0.12(0.50)\) & \(0.099\)\\
\(0.65L_t+0.35a_t\) & \(0.65(0.661)+0.35(0.099)\) & \(0.464\)\\
\midrule
\(R_t\) & \(0.8(0.759)+0.2(0.464)\) & \(\mathbf{0.700}\)\\
\bottomrule
\end{tabular}
\end{center}
\end{table*}

\section{Registered role-conditioned valuation}
\label{app:role-valuation}

This appendix gives the registered decomposition summarized in
\S\ref{sec:valuation}. It is unimplemented and has not been reported for any bank.

As implemented, \(h_v\) pools uses across roles. Role labels are not direct inputs,
but exposure and outcome changes can alter the score. A separate analysis asks whether a record serves
better as a decision path or as a qualifier, and neither question is answerable
from a role-blind score. The registered next step evaluates the score separately
under each role, \(h_v(\mathrm{P})\), \(h_v(\mathrm{S})\), and
\(\Delta_v=h_v(\mathrm{P})-h_v(\mathrm{S})\), each restricting the sums to uses with that role. Because \(z_s(v)\) is
recoverable from the recorded role map and the record's stage, no additional
instrumentation is needed. The contrast \(\Delta_v\) remains independent of
\(\ell\). One correction is required: both terms inherit their own
breadth factor, so unequal exposure alone moves \(\Delta_v\). At \(\tau=3\) with an
identity kernel and identical per-use quality, twenty primary uses against three
supporting uses give \(h_v(\mathrm{P})\approx0.50\) against
\(h_v(\mathrm{S})\approx0.24\), a spurious role preference caused by unequal exposure. \(\Delta_v\) is therefore interpretable only under matched exposure. We specify
two ways to report it: a pairing with
\(|N^{\mathrm{eff}}_v(\mathrm{P})-N^{\mathrm{eff}}_v(\mathrm{S})|\le\epsilon_N\),
or a common-breadth contrast that replaces both factors by their average,
\[
\begin{aligned}
\widetilde{\Delta}_v&=\bar{b}_v\Bigl[\bigl(Q_v^{+,\mathrm{P}}-Q_v^{+,\mathrm{S}}\bigr)\\
&\qquad-\lambda\bigl(Q_v^{-,\mathrm{P}}-Q_v^{-,\mathrm{S}}\bigr)\Bigr],\\
\bar{b}_v&=1-e^{-(\bar{N}_v-1)/\tau},\\
\bar{N}_v&=\tfrac{1}{2}\bigl(N^{\mathrm{eff}}_v(\mathrm{P})+N^{\mathrm{eff}}_v(\mathrm{S})\bigr),
\end{aligned}
\]
which equalizes the breadth factor. It does not remove differences in task
difficulty, exposure selection, or outcome attribution. The registered role
intervention supplies the matched pairing; the observational logs supply neither.
This decomposition remains unimplemented and unreported for any bank. It
carries the same version-associated status as \(h_v\).

\section{Composition order}
\label{app:compose}

Algorithm~\ref{alg:compose} is the live composition order behind
\S\ref{sec:orchestration}: primary synthesis, a zero-call host index, one local
note call per selected outer shard, and an admitted global link call only when at
least two note-bearing shards validate. A known local transport or protocol
failure degrades only that shard to empty notes with all its cards unlinked; a
known global failure degrades only links. Source, primary-synthesis, host, and
integrity failures fail closed.

\begin{algorithm*}[t]
\caption{Role-conditioned composition (implemented).}
\label{alg:compose}
\begin{algorithmic}[1]
\Require sealed \(\mathcal{C}_t\), role map \(z_t\), present-task evidence \(x_t\)
\Ensure artifact \(g_t\)
\If{\(z_t\) is infeasible}
  \State fail closed
\EndIf
\State \(P_t\leftarrow\mathrm{PrimarySynthesis}\bigl(\{v:z_t(v)=\mathrm{P}\},x_t\bigr)\)
\State \(\mathrm{cards}\leftarrow\mathrm{HostIndex}(\mathcal{C}_t)\)
\Comment{zero model calls}
\For{each outer shard \(s\) of \(\mathcal{C}_t\)}
  \State \(N_s\leftarrow\mathrm{LocalNotes}(P_t,\mathrm{cards}_s,x_t)\)
  \State on known local failure: \(N_s\leftarrow\emptyset\) and unlink all cards in \(s\)
\EndFor
\If{at least two shards have validated notes}
  \State \(R\leftarrow\mathrm{GlobalLinks}(\{N_s\},P_t)\)
\Else
  \State \(R\leftarrow\emptyset\)
  \Comment{skip global}
\EndIf
\For{each primary span \(p\in P_t\)}
  \State \(\gamma(p)\leftarrow\bigvee_{\rho:\mathrm{tgt}(\rho)=p}\gamma_\rho\)
  \State \(\mu(p)\leftarrow\bigvee_{\rho:\mathrm{tgt}(\rho)=p}\mu_\rho\)
\EndFor
\State render each \(v\in\mathcal{C}_t\) exactly once under \(z_t(v)\)
\State \Return \(g_t=(P_t,R,\mathrm{cards},\gamma,\mu)\)
\end{algorithmic}
\end{algorithm*}

\section{Registered self-correction design}
\label{app:correction}

This appendix states the registered extension summarized in
\S\ref{sec:valuation}. It is a proposed design, not a current capability. The
online relation/effect proxy is calibrated by a paired study under full exposure,
exact-version withholding, and a no-experience condition where feasible.
Contradictory events accumulate as
\(D_n(v)=\sum_{t=1}^{n}w_t[\mu_v(x_t)-e_t(v)]\), with reliability weights and a
minimum-evidence rule frozen before confirmatory outcomes are accessed; missing
and interaction-ambiguous events do not enter as zero-effect observations.
Sufficient counter-evidence may authorize a shadow successor while the
predecessor stays active, and acceptance requires three disjoint measurements:
repair gain \(G_{\mathrm{repair}}\), retention loss \(L_{\mathrm{retain}}\), and
new harm \(H_{\mathrm{new}}\), whose registered uncertainty bounds must jointly
satisfy
\begin{align*}
\operatorname{LCB}(G_{\mathrm{repair}})&\geq\delta_r,\\
\operatorname{UCB}(L_{\mathrm{retain}})&\leq\epsilon,\\
\operatorname{UCB}(H_{\mathrm{new}})&\leq\eta .
\end{align*}
Repair, anchor, and challenge tasks are disjoint from the online evidence stream,
and after qualification a separate untouched future-use stream evaluates the
committed version without writeback.

\section{Implemented episode order}
\label{app:online}

Algorithm~\ref{alg:online} describes one formation task:
orchestration produces \(g_t\) before the outcome, maturation writes
\(\mathcal{B}_{t+1}\) after it, and valuation reads the resulting log offline and
is not a step of the algorithm. Frozen evaluation disables the bank and
policy updates and uses the fitted role-policy mean without exploration.

\begin{algorithm*}[t]
\caption{\method{} on a formation task \(t\).}
\label{alg:online}
\begin{algorithmic}[1]
\Require task \(x_t\), bank \(\mathcal{B}_t\), statistics \(\{(A_z,b_z)\}\)
\Ensure guidance \(g_t\), outcome \(y_t\), bank \(\mathcal{B}_{t+1}\)
\State \(\widetilde{\mathcal{C}}_t\leftarrow\mathrm{Nominate}(\mathcal{B}_t,x_t)\)
\Comment{compact high-recall pass}
\State \(\mathcal{C}_t\leftarrow\mathrm{Select}(\widetilde{\mathcal{C}}_t,x_t)\)
\Comment{at most one revision per stage}
\State \(\mathcal{Z}\leftarrow\{z:\text{required primary stages of }z\text{ are occupied in }\mathcal{C}_t\}\)
\State \(\phi_t\leftarrow\phi(x_t,\mathcal{C}_t)\)
\State \(z_t\leftarrow\arg\max_{z\in\mathcal{Z}}
  \bigl(\theta_z^\top\phi_t+\alpha\sqrt{\phi_t^\top A_z^{-1}\phi_t}\bigr)\)
\State \(g_t\leftarrow\mathrm{Compose}(\mathcal{C}_t,z_t,x_t)\)
\Comment{initial guidance only}
\State \(y_t\leftarrow\mathrm{Act}(x_t,g_t)\);\; \(J_t\leftarrow\) protocol utility of \(y_t\)
\State \(R_t\leftarrow\mathrm{Shape}(J_t,c_t,\mathcal{C}_t,z_t)\)
\Comment{shaped reward; \(R_t\neq J_t\)}
\State \(A_{z_t}\leftarrow A_{z_t}+\phi_t\phi_t^\top\);\;
       \(b_{z_t}\leftarrow b_{z_t}+R_t\phi_t\)
\State write version-associated usage evidence for each \(v\in\mathcal{C}_t\)
\State \(\mathcal{B}_{t+1}\leftarrow\mathrm{Form}(\mathcal{B}_t,x_t,y_t)\)
\Comment{Algorithm~\ref{alg:form}}
\State \Return \(g_t,y_t,\mathcal{B}_{t+1}\)
\end{algorithmic}
\end{algorithm*}

\section{Hand-set constants}
\label{app:hparams}

Table~\ref{tab:wz} gives the role-reliance weights and Table~\ref{tab:hparams} the
remaining constants. None is tuned; each is a design choice whose sensitivity is
unmeasured.

\begin{table*}[t]
\caption{Reliance weights \(w_z\) over \((\mathrm{LT},\mathrm{MT},\mathrm{ST})\).
Hand-set and never verified; read by nomination, prompt-budget share, and the
credit split.}
\label{tab:wz}
\centering
\small
\begin{tabular}{lccc}
\toprule
\(z\) & \(w_z(\mathrm{LT})\) & \(w_z(\mathrm{MT})\) & \(w_z(\mathrm{ST})\)\\
\midrule
balanced & 0.34 & 0.33 & 0.33\\
LT-primary & 0.60 & 0.25 & 0.15\\
MT-primary & 0.20 & 0.60 & 0.20\\
ST-primary & 0.15 & 0.25 & 0.60\\
LT+MT-primary & 0.50 & 0.40 & 0.10\\
LT+ST-primary & 0.45 & 0.10 & 0.45\\
MT+ST-primary & 0.10 & 0.45 & 0.45\\
\bottomrule
\end{tabular}
\end{table*}

\begin{table*}[t]
\caption{Remaining hand-set constants, by decision.}
\label{tab:hparams}
\centering
\small
\begin{tabular}{llll}
\toprule
Decision & Symbol & Value & Role \\
\midrule
Maturation
 & \(\alpha_\sigma\) & \(\Pi_{[0.04,0.25]}(0.18\rho)\) & score-card EMA rate \\
 & \(\rho\) & \(\{1.0,0.8,0.65,0.35\}\) & rendering weight per exposure mode \\
 & \(\sigma^{\bullet}_v\) & \(0.5\) & prior for an unsourced record \\
 & \(n_{\min}\) & \(5\) & sources before MT grouping is eligible \\
 & \(\tau_{\mathrm{grp}}\) & \(0.30\) & similarity to group \\
 & \(\tau_{\mathrm{red}}\) & \(0.45\) & redundancy to prune \\
\midrule
Orchestration
 & \(\alpha\) & \(0.35\) & LinUCB optimism \\
 & \(\lambda_0\) & \(1\) & ridge initialization, \(A_z=\lambda_0 I\) \\
 & \(\beta\) & \(0.2\) & shaping weight in \eqref{eq:rw-final} \\
 & \(d\) & \(4\) & feature dimension under \(\phi^{\mathrm{sit}}\) \\
\midrule
Valuation
 & \(\tau\) & \(3\) & breadth saturation in \(h_v\) \\
 & \(\lambda\) & \(1\) & unitless price of harmful transfer \\
 & \(\kappa\) & \(0\) & confidence margin (no margin applied) \\
 & \(\omega_{vi}\) & \(1\) & applicability weight in reported runs \\
\bottomrule
\end{tabular}
\end{table*}

\section{Additional ALFWorld Results and Formation Context}
\label{app:alfworld-details}

\subsection{Formation and training context}
The three principal memory systems use a 300-task formation protocol. The reported training success rate for \method{} is 98.70\%.
The archive provides no independent summary for that value. MemRL
solves 270 of 300 training tasks and Memento-Skills solves 277. The
baseline logs do not identify all training games, so these totals
describe formation context only. The Qwen3.8 evaluation uses frozen GLM-derived stores.

\begin{table*}[t]
\caption{ALFWorld task families and official split sizes. The recorded system comparisons evaluate all 134 official unseen tasks.
Formation uses the training split; the seen split is reserved for development.}
\label{tab:alfworld}
\centering
\small
\begin{tabular}{lrrr}
\toprule
Task family & Train & Seen eval & Unseen eval\\
\midrule
Pick \& Place & 790 & 35 & 24\\
Examine in Light & 308 & 13 & 18\\
Clean \& Place & 650 & 27 & 31\\
Heat \& Place & 459 & 16 & 23\\
Cool \& Place & 533 & 25 & 21\\
Pick Two \& Place & 813 & 24 & 17\\
\midrule
All & 3{,}553 & 140 & 134\\
\bottomrule
\end{tabular}
\end{table*}
\subsection{Supplemental ALFWorld plots}
\label{app:result-plots}
The figures below reuse the same completed 20-step evaluations as Section~\ref{sec:results}. They introduce no new experiment or smaller-budget evaluation. Table~\ref{tab:alfworld-paired} gives the paired GLM-5.3 contrasts with MemRL and Memento-Skills. Table~\ref{tab:external-paired} compares the three additional GLM-5.3 controls and all five Qwen3.8 baselines.

\begin{table*}[t]
\caption{Paired differences in success for \method{} (ours) minus MemRL or Memento-Skills on identical GLM-5.3 games. Bootstrap intervals use 50{,}000
task resamples. McNemar tests are exact and two-sided; Holm correction is
applied across these two contrasts.}
\label{tab:alfworld-paired}
\centering
\small
\setlength{\tabcolsep}{5pt}
\begin{tabular}{@{}llrrrrr@{}}
\toprule
Actor & Baseline & Ours only & Other only & $\Delta$ (pp) & 95\% CI (pp) & Holm $p$\\
\midrule
GLM-5.3 & MemRL & 10 & 2 & +5.97 & [+1.49, +11.19] & 0.0771\\
GLM-5.3 & Memento-Skills & 4 & 1 & +2.24 & [-0.75, +5.97] & 0.3750\\
\bottomrule
\end{tabular}
\end{table*}

\begin{figure*}[t]
\centering
\includegraphics[width=\linewidth]{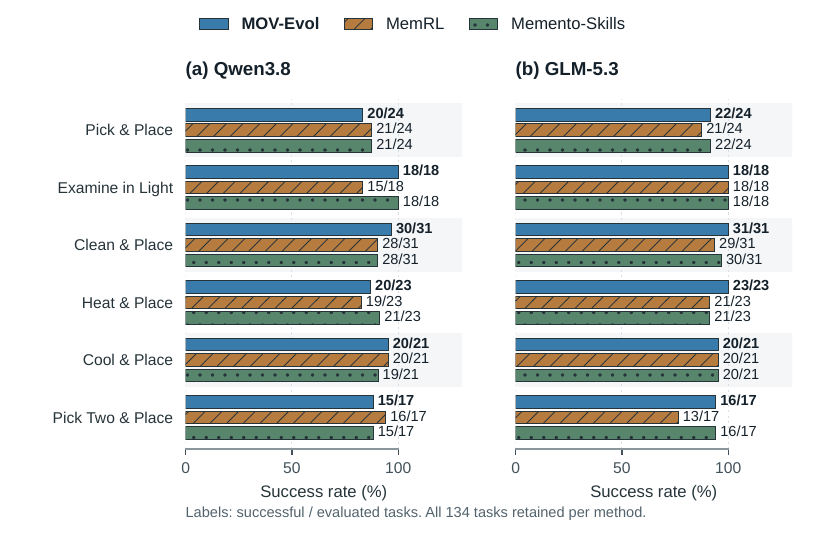}
\caption{Task-family success on the 134 official unseen ALFWorld tasks.
Both actor panels use a 0--100\% scale. Labels give successful and evaluated
task counts. Hatching distinguishes methods in grayscale. The 20-step cap and read-only
store apply throughout. Family cells are descriptive, and the
actor panels are not matched-formation actor-effect estimates.}
\label{fig:alfworld-family-success}
\end{figure*}
\begin{figure*}[t]
\centering
\includegraphics[width=\linewidth]{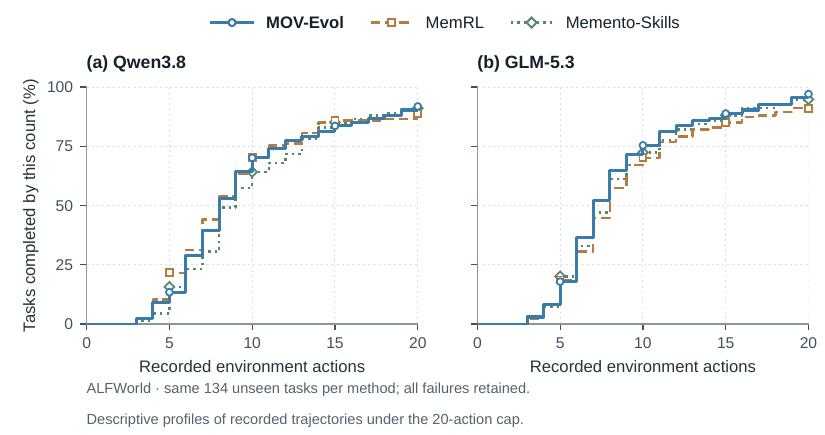}
\caption{Cumulative task completion in the recorded ALFWorld evaluations.
Each curve reports the fraction of all 134 tasks with a successful trajectory
ending by \(k\) environment actions; failures remain in the denominator.
Endpoints match the success rates in Table~\ref{tab:alfworld-overall}. The profiles reuse
existing 20-step evaluations from one formation run per system and describe
environment operations rather than computational cost.}
\label{fig:alfworld-completion-profile}
\end{figure*}

\subsection{Task-family outcomes}
\begin{table*}[t]
\caption{Games solved by each system and actor. Column headings give the
official unseen family sizes. Pick denotes Pick \& Place, and Two denotes
Pick Two \& Place.}
\label{tab:alfworld-family}
\centering
\small
\setlength{\tabcolsep}{5pt}
\begin{tabular}{@{}lrrrrrrr@{}}
\toprule
Method & Pick (24) & Light (18) & Clean (31) & Heat (23) & Cool (21) & Two (17) & Total\\
\midrule
\multicolumn{8}{@{}l}{\textit{Qwen3.8}}\\
\method{} & 20 & 18 & 30 & 20 & 20 & 15 & 123\\
Memento-Skills & 21 & 18 & 28 & 21 & 19 & 15 & 122\\
MemRL & 21 & 15 & 28 & 19 & 20 & 16 & 119\\
MemP & 20 & 17 & 26 & 20 & 18 & 15 & 116\\
Standard RAG & 20 & 18 & 25 & 19 & 18 & 14 & 114\\
No Memory & 19 & 16 & 26 & 19 & 17 & 4 & 101\\
\midrule
\multicolumn{8}{@{}l}{\textit{GLM-5.3}}\\
\method{} & 22 & 18 & 31 & 23 & 20 & 16 & 130\\
Memento-Skills & 22 & 18 & 30 & 21 & 20 & 16 & 127\\
MemRL & 21 & 18 & 29 & 21 & 20 & 13 & 122\\
MemP & 23 & 18 & 31 & 21 & 20 & 15 & 128\\
Standard RAG & 21 & 18 & 28 & 20 & 19 & 15 & 121\\
No Memory & 23 & 18 & 29 & 19 & 18 & 16 & 123\\
\bottomrule
\end{tabular}
\end{table*}

\subsection{Residual failure details}
All four GLM-5.3 \method{} failures reach the 20-action cap. Two of those
games also defeat both MemRL and Memento-Skills under GLM-5.3.
The task identifiers are
\begin{itemize}
  \item \raggedright\path{pick_and_place_simple-Watch-None-Safe-219/trial_T20190907_074643_810052};
  \item \raggedright\path{pick_cool_then_place_in_recep-}\allowbreak\path{Tomato-None-Microwave-10/}\allowbreak\path{trial_T20190909_102608_318800}.
\end{itemize}
Their GLM-5.3 \method{} traces exhaust the cap after prolonged target search. The
other two GLM-5.3 \method{} failures are a Pick Two \& Place task and a Pick \& Place
task.

\section{Formation bookkeeping}
\label{app:formation-details}

Each record carries a four-field score card \(\sigma_v\in[0,1]^4\) (utility,
stability, binding, transfer) updated after each use by an exponential moving
average, \(\sigma\leftarrow\Pi_{[0,1]}\bigl((1-\alpha_\sigma)\sigma+\alpha_\sigma\hat{\sigma}\bigr)\)
with \(\alpha_\sigma=\Pi_{[0.04,0.25]}(0.18\rho)\). Here \(\rho\) is the rendering
\emph{tier} of the exposure mode, one of \(\{1,0.8,0.65,0.35\}\) (fully rendered
primary, excerpt, card, supporting mention; Appendix~\ref{app:hparams}), so one
episode moves a card by at most \(0.18\rho\le0.18\). Neither clamp endpoint binds at any implemented tier;
\(\sigma^{\mathrm{bind}}_v\) is carried through unchanged. Consolidation reads the
cards through fixed, untuned thresholds (\(n_{\min}=5\),
\(\tau_{\mathrm{grp}}=0.30\), \(\tau_{\mathrm{red}}=0.45\)); Appendix~\ref{app:hparams}
collects every constant.

\section{Role-policy implementation details}
\label{app:role-policy-details}

\(\phi_t=\phi(x_t,\mathcal{C}_t)\) collects pre-action features under two
implemented schemas: \(\phi^{\mathrm{sit}}_t\in[0,1]^4\) (local dependency,
pattern reuse, generalization need, recovery need), used by current runs and scored over the task description with a deterministic
structural fallback; and \(\phi^{\mathrm{match}}_t\in[0,1]^5\), which adds
per-stage retrieval strength. The latter lets a fitted policy follow retrieval
instead of learning the need-to-stage mapping. Neither encodes a prior over \(\ell\); neither reads \(y_t\).
The policy is a disjoint linear contextual bandit with one ridge estimator per
template~\citep{li2010contextual}: \(A_z=\lambda_0 I\) and \(b_z=0\) initially,
only the played arm updated,
\(A_{z_t}\leftarrow A_{z_t}+\phi_t\phi_t^{\top}\) and
\(b_{z_t}\leftarrow b_{z_t}+R_t\phi_t\), and
\begin{align*}
U_z(x_t)&=\underbrace{\theta_z^{\top}\phi_t}_{\text{fitted mean}}
+\alpha\underbrace{\sqrt{\phi_t^{\top}A_z^{-1}\phi_t}}_{\text{optimism}},\\
z_t&=\operatorname*{arg\,max}_{z\in\mathcal{Z}(\mathcal{C}_t)}U_z(x_t),
\qquad \theta_z=A_z^{-1}b_z ,
\end{align*}
with \(\alpha=0.35\) and \(\lambda_0=1\). Three deviations matter. Admissibility
restricts the \(\arg\max\), so arms are offered at different rates and their
confidence widths are not comparable across tasks. Arms below two pulls are drawn
uniformly from the least-pulled set, so those pulls do not rely on the bonus. At
evaluation the bonus is dropped. The policy
holds \(|\mathcal{Z}|(d^{2}+d)=140\) parameters under \(\phi^{\mathrm{sit}}\), and
\(\theta_z\) is a coefficient of an external exposure choice, not a model weight.
During formation, the estimator is enabled: \(z_t\) is selected over the
admissible templates by the bandit, and \(\theta_z\) is updated online from
\(R_t\). At evaluation, the policy statistics are frozen. No regret result is established.

\section{Registered benchmark extensions}
\label{app:benchmark-extensions}

These protocols remain prospective. Partial, recovered, cross-version, and
failed runs described here remain outside the admitted main-table outcomes.
The completed exploratory ablations in Appendix~\ref{app:ablation-details}
are separate studies and do not complete these registrations.

\paragraph{SkillEvolBench.}
SkillEvolBench~\citep{lei2026skillevolbench} tests whether episodic experience
becomes a reusable procedure rather than remaining a task-local trace. Its 180
tasks cover code modification, API orchestration, data processing, document
transformation, research synthesis, and communication operations. The six
environments contain five latent procedural families each, and every family
contains the six role-conditioned tasks in Table~\ref{tab:skillevolbench}.
Tasks within a family share an underlying procedure but vary their surface form,
failure modes, and deployment context. Each task supplies an instruction and
fixture, deterministic public and hidden outcome tests, and process verifiers
that inspect the execution trace and resulting artifacts. A shallow or hard-coded solution therefore need not count as successful
procedural reuse.

\begin{table*}[t]
\caption{SkillEvolBench task roles. Each of the 30 families follows the same
acquisition--deployment progression; all acquisition tasks precede frozen
deployment within an environment.}
\label{tab:skillevolbench}
\centering
\small
\begin{tabular}{clp{7.5cm}l}
\toprule
Task & Phase & Role & Readout\\
\midrule
T1 & Acquisition & Base-procedure acquisition task & LSR\\
T2 & Acquisition & Enriched follow-up exposing a missing sub-capability & LSR\\
T3 & Acquisition & Surface-form variant preserving the procedure & LSR\\
T4 & Deployment & Skill need embedded in a broader context-shifted request & CSSR\\
T5 & Deployment & Adversarial variant offering brittle shortcut solutions & ARSR\\
T6 & Deployment & Target procedure composed with other skills & CompSR\\
\bottomrule
\end{tabular}
\end{table*}

Each environment is an independent lifelong episode with a fresh,
environment-scoped library. During T1--T3, logged instructions, tool calls,
file operations, commands, edits, outputs, tests, and final responses are
compacted into trajectory evidence and paired with verifier feedback. Skill
authoring is family-local: the task-solving agent may use the environment
library, whereas the author receives only same-family acquisition history and
skill state. Before T4--T6, the final library is frozen; the agent may retrieve
and apply it but cannot create, revise, retire, or otherwise modify it. The
library is reset before the next environment, preventing cross-environment
leakage. This separation tests maturation by requiring deployment success to use
experience formed before the evaluation instance, without test-time repair.
When replay is enabled, the original acquisition tasks are rerun under the same
frozen library, providing a separate local-recovery readout rather than evidence
of transfer.

We retain the six canonical official conditions: \texttt{no\_skill},
\texttt{raw\_trajectory\_rag}, \texttt{selfgen\_zero\_shot},
\texttt{selfgen\_experience\_always}, \texttt{curated\_static}, and
\texttt{curated\_with\_revision\_always}. Together they separate persistent
experience from base capability, direct episodic reuse, metadata-only skill
generation, and a gap-exposed curated initialization. \method{} starts from an
empty bank and follows the same acquisition--freeze lifecycle.
\texttt{raw\_trajectory\_rag}, which retrieves same-family acquisition
trajectories without procedural abstraction, is the primary control: the
contrast asks whether maturation preserves useful evidence beyond direct trace
replay, while \texttt{no\_skill} measures the value of persistence itself.

We follow official order A for the canonical matrix and use official orders
A/B/C for \method{} and \texttt{raw\_trajectory\_rag} to measure order
sensitivity. The five-seed ALFWorld rule is not imposed here, and no additional
non-canonical order is introduced. The verifier returns outcome, process, and
overall scores together with a binary success indicator; success rates are
averaged over the corresponding task sets. We report learning success rate (LSR)
on T1--T3 and, as the primary transfer endpoint, evaluation success rate (ESR)
on frozen T4--T6. ESR is decomposed into context-shift (CSSR), adversarial
(ARSR), and composition (CompSR) success. Replay success rate (RSR) is reported
separately when replay is enabled and is never substituted for ESR. Model calls, tokens, latency, and library-update counts record the cost of
additional skill authoring alongside these readouts.
Figure~\ref{fig:skillevolbench-protocol} summarizes this lifecycle and its
write boundary.

\paragraph{WebShop.}
WebShop~\citep{yao2023webshop} supplies a continuous task score rather than only
a binary outcome. The registered system-level protocol uses the full product
index and human instructions under the same frozen GLM-5.3 actor for \method{},
MemRL, and Memento-Skills. Each system acquires experience on 200 tasks and is
then evaluated on 500 disjoint tasks with a 15-step cap and independent frozen
state snapshots; no memory or control-policy writeback is allowed during
evaluation. Mean graded reward and exact/full-match purchases are reported
separately, alongside capped steps and scoped model-call, token, and latency
costs. This single-formation-run comparison supports no mechanism-attribution or
multi-seed stability claim. Role-fixed composition and exposure-matched studies remain
separate. If the protocol is not completed, no WebShop result is substituted
from the earlier 1,000-product synthetic-goal pilot.

\section{Registered common-protocol system evaluation}
\label{app:registered-systems}

The confirmatory ALFWorld extension uses 120 training tasks (20 per family),
five independent formation/order seeds, and initially empty banks and policies.
All 134 unseen tasks use frozen state. A separate 30-task development subset
supplies calibration. At most three recovery attempts are allowed during
formation, with no evaluation-time memory repair. This extension is distinct
from the archived 300-task protocol.

Matched conditions share the actor, source identities, train/test separation,
and budgets, with no fallback model. Outcomes are clustered by task and
formation seed. Cost records include failed calls, retries, tokens, latency,
storage, and updates; native and cost-adjusted utility receive a common-token
ceiling sensitivity analysis.

The external roster adds FlowEvo~\citep{ren2026flowevo} and
Skill-Pro~\citep{mi2026skillpro}. Parameter-trained D2Skill
\citep{tu2026d2skill} remains a separate native-protocol comparison.
No-memory, same-content flat, fixed hierarchy, and component removals are
internal controls. Failed identity, budget, or freeze gates exclude admission,
not the record of the attempt. Separate calibration tasks test formation
differences, role manipulability, and exact-version withholding. Calibration
outcomes and post-result diagnostics are never pooled with confirmatory
outcomes; the current system results do not replace these tests.

\newcommand{\creditPilotRows}{%
Acquisition & 0.86110 (2/3) & 0.81943 (1/3)\\
Frozen deployment & 0.76110 (1/3) & 0.74723 (1/3)\\%
}

\newcommand{\roleFollowupRows}{%
\multicolumn{6}{@{}l}{\emph{Scheduled primary attempts}}\\
Adaptive & 268 & 76 & 1 & 190 & 1\\
Fixed LT-heavy & 268 & 72 & 4 & 192 & 0\\
\addlinespace[2pt]
\multicolumn{6}{@{}l}{\emph{Selected recovery attempts}}\\
Adaptive & 165 & 150 & 10 & 5 & 0\\
Fixed LT-heavy & 171 & 155 & 5 & 11 & 0\\%
}

\newcommand{\webshopSensitivityRows}{%
Omit summary field & 16 & 0.74583 & 0.74583 & $0.00000$ & 7/7 & 0/16/0\\
Remove selection and guidance & 16 & 0.78438 & 0.80625 & $+0.02188$ & 8/8 & 1/14/1\\
Disable progressive shortlisting & 16 & 0.69688 & 0.71250 & $+0.01563$ & 5/6 & 1/14/1\\
Use a tool for final selection & 32 & 0.69732 & 0.71243 & $+0.01510$ & 12/13 & 2/29/1\\
Select after first search (development) & 8 & 0.68542 & 0.90208 & $+0.21667$ & 3/5 & 4/4/0\\
Select after first search (confirmation) & 64 & 0.78483 & 0.78145 & $-0.00339$ & 38/37 & 4/56/4\\
Give feedback on a repeated page & 32 & 0.70729 & 0.76823 & $+0.06094$ & 15/17 & 3/28/1\\%
}

\section{Completed exploratory ablations}
\label{app:ablation-details}

\subsection{ALFWorld memory and role-policy controls}
\label{app:r10-ablation}
R10 is an exploratory comparison of three frozen evaluation pipelines.
Earlier outcomes on this benchmark were already known when its protocol
was registered. It is therefore not an untouched confirmatory test.
All variants use GLM-5.3 with high reasoning, no fallback model, and a
20-action cap. Full \method{} and fixed-balance roles share the same frozen
parent bank; no-memory disables access to that bank. The source snapshot,
task manifests, configurations, and result records identify the cohort
separately from Table~\ref{tab:alfworld-overall}.

\paragraph{Interventions and outcome accounting.}
No-memory changes the memory-enabled and broader mechanism-enabled flags.
Fixed-balance changes only the role-policy-enabled flag in the frozen
configuration. Candidate selection is performed independently across variants.
These are pipeline interventions, not a fixed-candidate role comparison or
a test that removes only semantic memory content.

Each of the 134 evaluation games has one primary attempt per variant.
Table~\ref{tab:r10-ablation} retains all 402 attempts, including system failures.
An 18-attempt calibration phase is separate. A later recovery queue contains
39 outcome-selected attempts, including one calibration retry; none replaces
a primary outcome. Exact result, configuration, and memory-binding hashes
were rechecked for all 402 primary evaluation cells. Model identity and
copied-bank immutability use the existing verified execution attestations;
this reanalysis does not rerun the experiments.

\paragraph{Paired uncertainty and sampling dependence.}
The registered analysis resamples 134 game identities jointly across variants,
using 10,000 draws and seed 20261111. Full \method{} succeeds on 13 games where
no-memory fails, while no-memory succeeds on seven where full \method{} fails.
The corresponding discordant counts against fixed-balance are eight and six.

The games span 47 goal-task directories. An existing post-result sensitivity
analysis resamples these directories, retaining all their games and variant
outcomes together. It uses 20,000 draws and seed 20261113, with the ratio of
sampled success differences to sampled game counts as its estimator.
The 95\% intervals are [$-2.96$, +12.59] points for full minus no-memory and
[$-3.01$, +6.02] for full minus fixed-balance. Both include zero, consistent
with the registered game-level analysis. Additional shared-scene dependence
is not modeled.

\paragraph{Recorded overhead and role choices.}
Mean recorded worker time is 40.08 minutes per primary attempt for full \method{},
11.97 for no-memory, and 40.71 for fixed-balance. These measurements include
service conditions and omit some setup and probe costs. They are neither
complete billed cost nor a controlled latency benchmark.
Initial role reports are available for 131 full-\method{} attempts: 122 use
MT-heavy, eight LT-heavy, and one ST-heavy; three reports remain missing.
This distribution motivates a development-selected fixed-policy comparator,
without establishing adaptive-role benefit.

\subsection{WebShop selection and actor interventions}
\label{app:webshop-ablation}
WebShop~\citep{yao2023webshop} assigns graded rewards in $[0,1]$ for
how well a purchase meets a goal. We compare each variant with its own
operational \method{} control on matching session IDs and goal text.
Both arms had the same 200-task formation exposure, a GLM-5.3 actor and
a 15-action cap. Table~\ref{tab:webshop-ablation} covers memory and
selector removals, two changes to selection, and an intervention on the
actor. The source gives the paired rewards for all 18 completed cohorts,
including development screens and replications. Each comparison uses
its own task roster.

\begin{table*}[t]
\caption{WebShop interventions on matched goals. Rewards are means on
the $[0,1]$ scale. $\Delta$ is variant minus control. Perfect gives
counts for control and variant, in that order. W/T/L counts goals on
which the variant earned a higher, equal, or lower reward. The 64-goal
confirmation combines two prespecified blocks of 32.}
\label{tab:webshop-ablation}
\centering
\small
\setlength{\tabcolsep}{4pt}
\begin{tabular}{@{}lrrrrrr@{}}
\toprule
Intervention & Goals & Control & Variant & $\Delta$ & Perfect & W/T/L\\
\midrule
\webshopSensitivityRows
\bottomrule
\end{tabular}
\end{table*}

\paragraph{Which memory fields and selectors matter?}
Removing the summary field preserved use conditions, steps, and
verification fields. The two arms selected different records on all 16
goals, yet every paired reward tied. Removing the whole selection and
guidance stack jointly disabled retrieval, shortlisting, final selection,
decision-state prefetch, learned reliance, guidance and credit. The
variant left the bank unconsulted. Mean reward rose by 0.02188. The
paired 95\% interval was $[-0.04688,+0.11250]$ (20,000 bootstrap draws,
seed 0). Across these 16 tasks, recorded actor, final-selector and
shortlist tokens totaled 1,594,025 for the control and 113,959 for the
variant. Formation and preparation costs fall outside these totals.

An earlier whole-stack cohort had 16 complete \method{} pairs but stopped
during its native-baseline evaluation. Its control and variant mean
rewards were 0.61667 and 0.58958, reversing the direction observed on the
later cohort. Disabling only progressive shortlisting changed two of 16
rewards. Requiring the final selector to use a named tool changed three
of 32. The table retains the direction of each paired change.

\paragraph{When to select memory.}
The search-first variant let the actor search once, then selected its
memory records with the first search result in view. In development it
raised mean reward by 0.21667 on eight goals. We froze the variant for
two further blocks of 32 goals. The differences reversed sign across
blocks ($+0.01406$ and $-0.02083$). Across the 64 goals the mean
difference was $-0.00339$ with a paired 95\% interval of
$[-0.03802,+0.03177]$. The bootstrap resampled paired goals within each
block (20,000 draws, seed 20261117).

\paragraph{Feedback when a page recurs.}
A separate pilot supplied feedback about the actor's earlier action
when it encountered the same observation and action menu again. Both
arms used the same selector policy before acting. Perfect outcomes
rose from 15 to 17 in 32 sessions. Mean reward rose from 0.70729 to
0.76823, with three improvements, one decline, and 28 ties. Four changed
rewards account for the entire difference. Independent confirmation of
this actor intervention remains open.

\subsection{ALFWorld role assignment with fixed candidates}
\label{app:role-followup}
We compared adaptive roles with a fixed policy that favors long-term
records. The two arms received the same selected
records for each game from one frozen parent bank. We chose the fixed
policy on 12 development games (96 attempts across the policies). Two
fixed policies solved all 12. The prespecified action-count tie-break
selected LT-heavy, with 98 valid actions versus 100.

\begin{table}[t]
\caption{ALFWorld role-policy outcomes. Each primary arm had two attempts
on each of 134 games. Task and Sys.\ denote task and system failures.
Unk.\ denotes missing evidence. Recovery counts refer to a later set
selected from failed primary attempts.}
\label{tab:role-followup}
\centering
\small
\setlength{\tabcolsep}{3pt}
\begin{tabular}{@{}lrrrrr@{}}
\toprule
Policy & $n$ & Solved & Task & Sys. & Unk.\\
\midrule
\roleFollowupRows
\bottomrule
\end{tabular}
\end{table}

On the 536 scheduled attempts, adaptive roles had 76 verified successes
and fixed roles had 72 (Table~\ref{tab:role-followup}). Six required
actor reports were missing for one adaptive attempt. Its score remains
unknown. Allowing that outcome to range from failure to success gives
an observed adaptive-minus-fixed gap of $+1.49$ to $+1.87$ percentage
points. This range reflects the missing outcome only. System failures
accounted for 382 attempts. They remain in the scheduled denominator
as a separate outcome class.

The final recovery run completed 336 attempts selected from 332 primary
system failures and four primary task failures. Adaptive roles solved
150 of 165, and fixed roles solved 155 of 171. The arms retried different
sets of failed attempts. Those rates describe recovery on the selected
cases. They cannot identify how often either policy would succeed on
the full held-out roster under reliable execution.

\subsection{SkillEvolBench credit assignment}
\label{app:skill-credit}
We compared two training rules in one SkillEvolBench procedural family
(E2-LS1). Each version started with an empty bank and used GLM-5.3 on
the same three acquisition tasks. Under the earlier rule (R55), a
selected skill could receive credit even when its use was unobserved.
The revised rule (R63) credited the coordination action for the episode
and required a recorded actor read before updating an individual skill.
On the third acquisition task, both actors earned full reward without a
recorded read of the selected skill. Only R55 updated that skill.

\begin{table}[t]
\caption{SkillEvolBench mean verifier reward and full passes (in
parentheses) on E2-LS1. Both arms used the same three tasks within
each phase.}
\label{tab:skill-credit}
\centering
\small
\setlength{\tabcolsep}{4pt}
\begin{tabular}{@{}lrr@{}}
\toprule
Phase & Earlier rule & Access-based credit\\
\midrule
\creditPilotRows
\bottomrule
\end{tabular}
\end{table}

We froze each resulting bank for T4--T6. After an interruption before
the actor ran, R63 resumed from its archived frozen bank. All three
deployment tasks have paired verifier scores (Table~\ref{tab:skill-credit}).
Both versions earned 1.0000 on T4 and 0.7500 on T5. On T6, reward was
0.5333 for R55 and 0.4917 for R63. One training run per rule in one
family leaves the effect on other tasks unresolved. The intervention
changed which skills received training credit. Testing Valuation
requires predicting later outcomes for exact versions at matched exposure.

\paragraph{A separate check on Maturation.}
We compared Maturation with the one-pass control on nine acquisition
traces from families E3-LS2 through E3-LS4. The final run produced all
three planned pairs of banks. The protocol called for two blinded
ratings per bank on three rules about sorting, missing values and join
keys. Both methods retained all three rules in the two pairs with
complete ratings. One control bank received only one rating, leaving
its pair unscored.
This study ended before native deployment. Its rule scores describe
the stored procedures.

\begin{table*}[t]
\caption{Representative comparison targets, grouped by the decision they
make explicit. Entries describe inspected mechanisms, not an exhaustive feature
matrix or a claim that each method lacks the other operations. The final column
gives the control for each proposed distinction. Section~\ref{sec:ablations}
reports the formation and role-policy evidence.}
\label{tab:related-decisions}
\centering
\small
\begin{tabular}{@{}>{\raggedright\arraybackslash}p{2.5cm}>{\raggedright\arraybackslash}p{4.7cm}>{\raggedright\arraybackslash}p{5.8cm}@{}}
\toprule
Reference & Explicit decision or represented object & Discriminating \method{} control \\
\midrule
ExpeL; AWM & Edited insights; induced reusable workflows & Matched-source flat and one-shot formation \\
A-Mem; MSCE & Memory links and context; evidence-grounded policies and boundaries & Stage labels separated from proposed applicability \\
MACLA; UCE & Hierarchical procedures and playbooks; typed context units & Same-evidence structural controls; matched complete systems \\
MemRL & Outcome-valued episodic retrieval & Fixed candidates before varying roles \\
ASSAY; XSkill & Skill exposure; task-conditioned experience rewriting & Exact-version role and role-fixed expression contrasts \\
Memento-Skills; Skill-Pro & Skill-artifact revision and candidate scoring & Offline transfer prediction beyond ordinary credit \\
\bottomrule
\end{tabular}
\end{table*}

\section{Additional comparison targets}
\label{app:related-comparisons}

\paragraph{Forming reusable experience.}
Reflexion converts task feedback into verbal memory~\citep{shinn2023reflexion}.
ExpeL combines edited cross-task insights with retrieved successful
trajectories~\citep{zhao2024expel}, while Voyager and Agent Workflow Memory
build executable skills and reusable workflows, respectively
\citep{wang2023voyager,wang2025awm}. Adaptive organization is also established:
A-Mem creates links and evolves contextual descriptions~\citep{xu2025amem};
RecMem consolidates recurrent information while retaining fine-grained
records~\citep{dai2026recmem}; and MSCE grounds policies, applicability
boundaries, and lifecycle decisions in stored evidence~\citep{tang2026msce}.
MACLA combines hierarchical procedures, Bayesian selection, contrastive
refinement, and conditional playbooks~\citep{forouzandeh2026macla}. UCE
organizes Memory, Strategy, Workflow, and Skill entries with type-specific
generation and usage-based fitness~\citep{zhu2026uce}.

These methods already cover abstraction, source retention, hierarchy, and
boundary revision. \method{}'s formation proposal separates a record's derivation
stage from the content and applicability proposed for that version. The relevant
test holds source evidence and formation budget fixed, then measures reuse and
exception retention. A one-shot method using the same evidence or a flat
bank could match Maturation on either measure. Counting ST/MT/LT records
alone cannot resolve that question. SkillEvolBench's acquisition--deployment split offers a direct
way to distinguish learning a source task from reusing its
procedure~\citep{lei2026skillevolbench}.

\paragraph{Retrieval, adaptation, and joint expression.}
MemRL combines semantic retrieval with learned episodic-memory
utility~\citep{zhang2026memrl}. ASSAY uses randomized masking to estimate
task-conditioned skill effects and suppress predicted harmful
skills~\citep{wang2026assay}; SkillSmith models interactions among co-activated
skills for context allocation~\citep{wei2026skillsmith}. XSkill rewrites
retrieved experiences and integrates them with task-level
skills~\citep{jiang2026xskill}, and ReMe adapts retrieved experience to the
current task~\citep{cao2026reme}. Contextual selection, interaction modeling, and post-retrieval adaptation are
established capabilities.
\method{} studies expression after membership and exact source versions are fixed.
Its role intervention changes which records supply the primary path; its
composition intervention fixes those roles and changes the attached relations.
Both require behavior and utility measurements, because an inspectable prompt
does not establish how the action model uses it. Candidate quality, context
length, and record position remain alternative explanations unless controlled.

\paragraph{Outcome-driven revision and version evidence.}
Memento-Skills updates external skill artifacts through a read--write
loop~\citep{zhou2026mementoskills}. Skill-Pro proposes procedural edits,
verifies candidates against prior trajectories, and maintains scores for
pruning~\citep{mi2026skillpro}. MSCE backfills outcome evidence, and SkillSmith
retains version-scoped failure information~\citep{tang2026msce,wei2026skillsmith}.
\method{} therefore treats maintenance and exact-version history as existing
capabilities. Its Valuation proposal asks:
does separating nonredundant positive support, positive-use quality, and harmful
evidence improve prediction of future reuse? The current score is an offline
diagnostic. It neither identifies a version's causal contribution under joint
exposure nor qualifies a successor for live deployment.

\paragraph{Scope of the comparison.}
Table~\ref{tab:related-decisions} identifies controls, not a priority claim.
The ALFWorld runs cover MemRL, Memento-Skills, MemP, episodic retrieval
with Standard RAG, and the No Memory control. The remaining papers inform
the design of the mechanism tests. UCE's published
ALFWorld evaluation uses a different actor/generator configuration and a
50-step cap~\citep{zhu2026uce}, so its result cannot be ranked directly against
\method{}'s 20-step outcomes. Published gains under another protocol do not supply
missing matched baselines for this paper. Human-memory research provides a
functional motivation for retaining both event-specific and shared
representations~\citep{mcclelland1995cls,sekeres2018transformation}; it supplies
neither a biological equivalence nor evidence that \method{}'s design improves behavior.

\section{Additional ALFWorld baselines}
\label{app:added-baselines}
\begin{table*}[t]
\centering\small
\caption{Added systems on the same 134 unseen games for each actor. The last three columns pair each control with \method{} under that actor. Discordant counts are games solved only by \method{} or only by the control, in that order. Intervals for the percentage-point difference use 50,000 paired game resamples. Holm correction covers the three added GLM-5.3 controls or all five Qwen3.8 baselines.}
\label{tab:external-paired}
\setlength{\tabcolsep}{4.5pt}
\begin{tabular}{@{}llrrrrr@{}}
\toprule
Actor & System & Solved & Success (\%) & Discordant & $\Delta$ pp [95\% CI] & Holm $p$\\
\midrule
GLM-5.3 & \method{} & 130/134 & 97.01 & --- & --- & ---\\
GLM-5.3 & No Memory & 123/134 & 91.79 & 9/2 & +5.22 [+0.75, +10.45] & 0.1309\\
GLM-5.3 & Standard RAG & 121/134 & 90.30 & 11/2 & +6.72 [+1.49, +11.94] & 0.0674\\
GLM-5.3 & MemP & 128/134 & 95.52 & 4/2 & +1.49 [-2.24, +5.22] & 0.6875\\
\midrule
Qwen3.8 & \method{} & 123/134 & 91.79 & --- & --- & ---\\
Qwen3.8 & MemRL & 119/134 & 88.81 & 11/7 & +2.99 [-2.99, +8.96] & 0.9614\\
Qwen3.8 & Memento-Skills & 122/134 & 91.04 & 8/7 & +0.75 [-5.22, +6.72] & 1.0000\\
Qwen3.8 & No Memory & 101/134 & 75.37 & 29/7 & +16.42 [+8.21, +24.63] & 0.0016\\
Qwen3.8 & Standard RAG & 114/134 & 85.07 & 15/6 & +6.72 [+0.00, +13.43] & 0.3134\\
Qwen3.8 & MemP & 116/134 & 86.57 & 12/5 & +5.22 [-0.75, +11.19] & 0.4304\\
\bottomrule
\end{tabular}
\end{table*}

Table~2 of \citet{zhang2026memrl} compares No Memory, RAG, Self-RAG, Mem0,
and MemP on 140 seen ALFWorld games with GPT-5-mini. We selected three of
these comparisons to vary what the actor can read about past games. We use
MemRL's retrieval depth of three and run the methods on our 134 unseen games.
Memento-Skills evaluates its Read--Write control on GAIA and HLE. That control
retains skill retrieval and execution while disabling attribution, rewriting,
and discovery~\citep{zhou2026mementoskills}.

\paragraph{Shared actor and memory.}
All three controls use the local MemRL actor's ReAct prompt, one fixed
demonstration for the current task family, action parser, and current game history.
No Memory uses these inputs alone. The separate R10 memory-removal arm
uses the \method{} controller (Section~\ref{sec:ablations}).
Standard RAG adds the observations,
actions, and outcomes of the three training goals nearest to the test goal
by E5-base-v2 cosine similarity. Its pool contains all 120 available GLM
training episodes, 20 per family, including 12 failures. Replay against the
training manifest verified the identities, actions, and terminal rewards.

For MemP, we adapted the authors' Proceduralization, Query, and Validation
variant~\citep{fang-etal-2026-memp}. GLM-5.3 wrote one procedure for each of
the 108 successful source episodes, using the ALFWorld action vocabulary.
The actor receives the three nearest procedures with their supporting
trajectories. Both retrieval methods use the local MemRL implementation's
E5 encoder. The published MemRL experiment used
\texttt{text-embedding-3-large}~\citep{zhang2026memrl}.
The archived source trajectories were collected with
GLM-5.2. The actor in the GLM evaluation is GLM-5.3 throughout.
These 120 recovered histories give the added controls a different formation
budget from the 300-task protocol in the original comparison.

\paragraph{Transfer to a new actor.}
We selected \texttt{qwen3.8-27b-fp8} on four training states before testing.
It returned an admissible command on all four. Median response time was
5.67 seconds (GLM-5.3, 6.85). In the full evaluations, Qwen3.8 and GLM-5.3
took 3.70 and 6.23 seconds per No Memory action at the median. The respective
medians were 5.81 and 8.93 seconds for Standard RAG, and 6.06 and 8.68 for
MemP. Timings exclude earlier failed requests and retry delays. One GLM RAG
action lacks timing metadata. Histories and reply lengths varied by actor.

For Qwen3.8 we froze the GLM-derived stores of the five memory-equipped systems.
\method{} used the R10 full controller with its 300-episode terminal bank
and learned role policy, with test-time updates disabled. The R10 full
configuration completed 124/134 games with GLM-5.3
(Table~\ref{tab:r10-ablation}). The 130/134 GLM-5.3 result in
Table~\ref{tab:alfworld-overall} comes from the original system comparison.
All six systems act on identical game files with Qwen3.8 and thinking
disabled. The Qwen template takes one leading system message. Where
the native prompts supplied two, we joined their contents in order.

\paragraph{MemRL and Memento-Skills transfer.}
We restored the exact stores used to evaluate both baselines with GLM-5.3.
They were formed with GLM-5.2. MemRL's checkpoint holds 120 records and
their learned Q-values. Its native reader searches five query clusters
and ranks candidates by equally weighted normalized similarity and Q.
It retrieved the same three records on all 134 games, in two orders.
The reconstructed initial prompts matched the archived message
and character counts on all 134 games. Memento-Skills ranks 28 learned skills by similarity,
utility, and task family. We reproduced all five selected skill IDs in
order on each game and rendered the archived retrieval scores in the
prompt. Both stores remained frozen throughout evaluation.

\paragraph{Scoring and recovery.}
No Memory, Standard RAG and MemP map an empty reply to \texttt{look}. This occurred
nine times with GLM-5.3 and never with Qwen3.8. All unsuccessful
games for these controls reached the action limit. In the MemRL and Memento-Skills
Qwen3.8 runs, malformed replies triggered a retry at the same state.
Well-formed commands consumed a step even when they had no effect.

After an initial \method{} run lost seven workers simultaneously, we repeated all 134
games with the frozen configuration. The simulator recorded 109 goals
and nine action-limit failures. The other 16 games had technical
interruptions. Twelve stopped before the first environment action. Eight
had invalid actor replies, five had selector errors, one had a guidance
composer error, and two had valid empty selections that the runner rejected.

We recorded the retry rules before resuming all 16 interrupted games.
We kept the other 118 outcomes. Replay restored all 24 earlier environment
actions and matched all 83 archived actor inputs byte for byte. At the same
state we allowed five more format corrections after the original three,
or up to three retries for a failed setup call. A valid empty selection
supplied no retrieved memory. Model retries consumed no environment actions.
One game still stopped. Before continuing it, we specified a parser change
that moves a single misplaced decision annotation to its expected field.
The host validated the original model-selected action and annotation.
Fourteen resumed games reached the goal. The two with empty selections
exhausted their actions. All 11 final failures used 20 actions.

MemRL retried 13 empty action fields. Memento-Skills retried one
truncated reply. In two Memento-Skills games the gateway returned six
consecutive errors before delivering a reply. We resent the same request
without streaming and continued from the nine or six actions already
executed. Both games reached the 20-action limit. Independent simulator
replays reproduced all 1,280 MemRL actions, 1,359 Memento-Skills actions,
1,305 \method{} actions under Qwen3.8, and 7,651 actions for the six
earlier control evaluations.

\section{Reproducibility and artifact status}
The source includes all 1,608 game-level outcomes for the 12 actor--system
combinations. Each row records the game identity, task family, goal
completion, and action count. The plotting code joins systems by game and
reproduces Figure~\ref{fig:alfworld-system-results}, the family breakdown,
and the action profiles. A separate script verifies the 16 Qwen3.8
continuations and reproduces the eight paired tests in
Table~\ref{tab:external-paired}. Section~\ref{sec:setup} specifies the
splits, and Appendix~\ref{app:ablation-details} documents the R10 protocol.
For Figure~\ref{fig:maturation-ablation}, the source includes the two
blinded ratings for each bank and rule and the 48 scheduled held-out
outcomes. The figure script recomputes the paired sign-flip test.

The source also contains outcomes, recorded extra actions and counts of steps with the frozen
placement procedure in guidance for all 24 episodes in the 12-game Maturation study, outcome records for the role-policy comparison and its selected
recoveries, paired rewards from 18 completed WebShop cohorts, and the
12 SkillEvolBench credit-pilot scores. A Python script recomputes the
supplementary tables and the two-block WebShop interval.

\end{document}